\ifdefined\pdfminorversion\pdfminorversion=7\relax\fi
\PassOptionsToPackage{table}{xcolor}
\documentclass[10pt,letterpaper]{uconn}

\usepackage{amsmath,amsfonts,bm}

\def\eqref#1{(\ref{#1})}

\def\1{\bm{1}}

\DeclareMathAlphabet{\mathsfit}{\encodingdefault}{\sfdefault}{m}{sl}
\SetMathAlphabet{\mathsfit}{bold}{\encodingdefault}{\sfdefault}{bx}{n}

\usepackage{booktabs}
\usepackage{amsmath,amssymb}
\usepackage{xcolor}
\usepackage{colortbl}
\usepackage{placeins}
\definecolor{oursrow}{HTML}{E9ECF8}
\usepackage{array}
\usepackage{tabularx}
\usepackage{xltabular}
\usepackage{float}
\usepackage{wrapfig,needspace}
\makeatletter
\newcommand{\finishwrap}{%
  \par
  \ifnum\c@WF@wrappedlines>\@ne
    \begingroup
    \@tempdima=\baselineskip
    \multiply\@tempdima by \numexpr\c@WF@wrappedlines-1\relax
    \vskip\@tempdima
    \endgroup
  \fi
  \WFclear}
\makeatother
\definecolor{caseink}{HTML}{3B4BA0}
\definecolor{casebg}{HTML}{F3F4F8}
\newtcolorbox{casebox}[1]{enhanced, breakable, colback=white, colframe=caseink!55, boxrule=0.5pt, arc=1.5pt,
  fontupper=\small,
  left=9pt, right=9pt, top=9pt, bottom=4pt, before skip=7pt, after skip=5pt,
  title={#1}, fonttitle=\bfseries\small, coltitle=white,
  attach boxed title to top left={xshift=8pt, yshift=-\tcboxedtitleheight/2},
  boxed title style={colback=caseink, colframe=caseink, boxrule=0pt, arc=1pt, left=5pt, right=5pt, top=2pt, bottom=2pt}}
\newtcolorbox{caserecord}[1]{enhanced, colback=casebg, colframe=casebg, boxrule=0pt, arc=1pt,
  left=8pt, right=8pt, top=6pt, bottom=3pt, before skip=6pt, after skip=4pt,
  fontupper=\ttfamily\footnotesize, title={#1}, fonttitle=\bfseries\scriptsize, coltitle=caseink,
  attach boxed title to top right={xshift=-8pt, yshift=-\tcboxedtitleheight/2},
  boxed title style={colback=oursrow, colframe=oursrow, boxrule=0pt, arc=1pt, left=4pt, right=4pt, top=1.5pt, bottom=1.5pt}}
\newcommand{\casestep}[2]{\par\vspace{2pt}\noindent\textbf{#1.\ #2}\ }

\title{%
  \texorpdfstring{\raisebox{-0.45em}[0pt][0pt]{\includegraphics[height=1.6em]{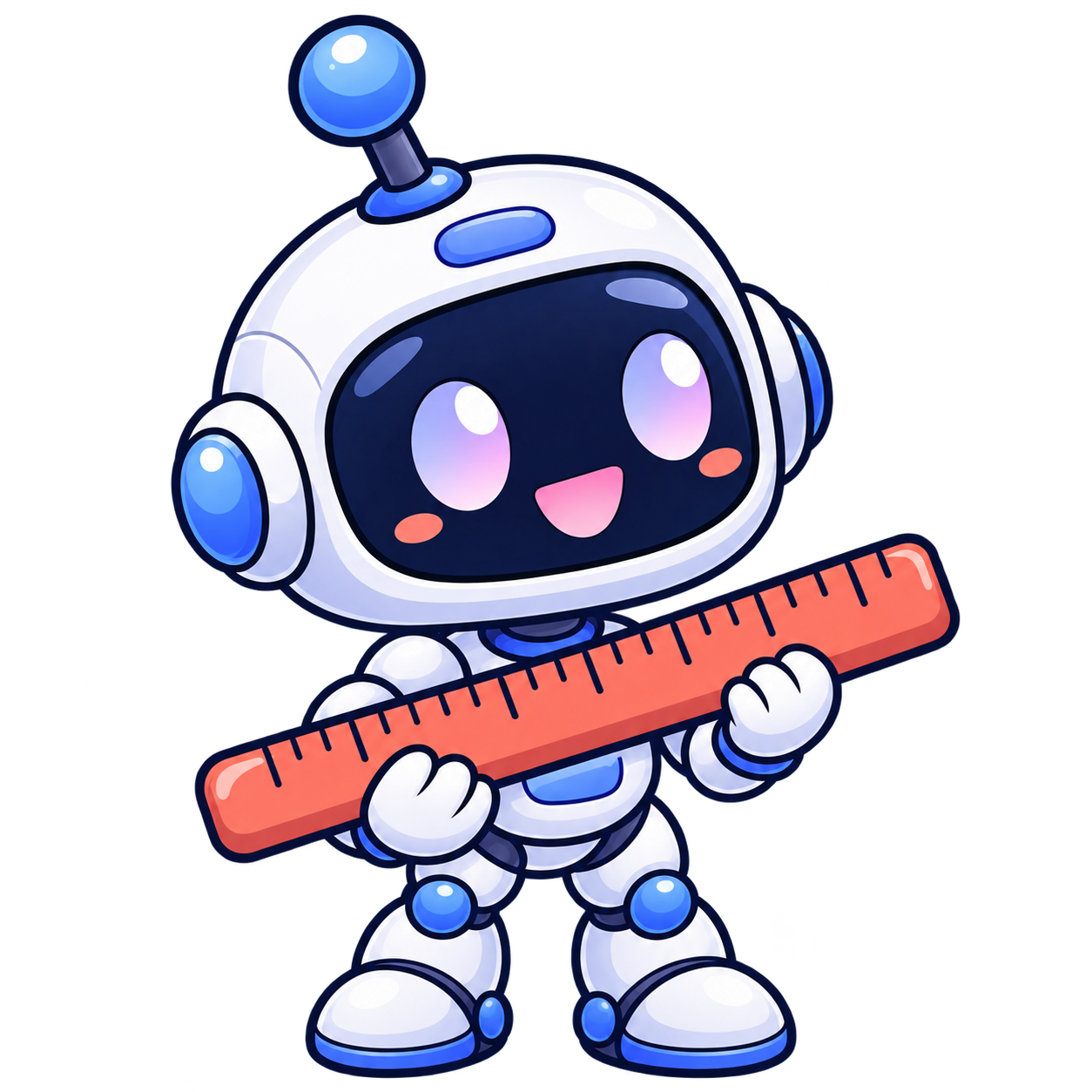}}\hspace{0.25em}}{}%
  Ruler-SI: Noise-Calibrated Adaptive Validation for \\ Agent Self-Improvement}

\author{%
  Ziming Li\textsuperscript{1},
  Jiatan Huang\textsuperscript{1},
  Xiaoguang Guo\textsuperscript{1},
  Xiao-ming Wu\textsuperscript{2},\\[3pt]
  Zehong Wang\textsuperscript{3},
  Yanfang Ye\textsuperscript{3},
  Chuxu Zhang\textsuperscript{1}}
\affiliation{%
  \textsuperscript{1}University of Connecticut\quad
  \textsuperscript{2}Nanyang Technological University\quad
  \textsuperscript{3}University of Notre Dame}
\runningtitle{Ruler-SI}
\projecturl{https://zmli6.github.io/project/ruler-si}
\sourcecode{https://github.com/zmli6/ruler-si}
\dataurl{https://huggingface.co/datasets/zmli/ruler-si/tree/main}
\contactemails{ziming.li@uconn.edu}{chuxu.zhang@uconn.edu}
\hypersetup{
  pdftitle={Ruler-SI: Noise-Calibrated Adaptive Validation for Agent Self-Improvement},
  pdfauthor={Ziming Li, Jiatan Huang, Xiaoguang Guo, Xiao-ming Wu, Zehong Wang, Yanfang Ye, Chuxu Zhang},
  pdfsubject={Noise-calibrated adaptive validation for agent self-improvement},
  pdfkeywords={Ruler-SI, self-improving agents, adaptive validation, evaluation noise}
}
\paperabstract{
Reliable evaluation is central to self-improving agents. However, evaluation noise makes it difficult to distinguish genuine improvements from random fluctuations. Existing validation strategies often rely on predefined acceptance criteria or fixed evaluation budgets. Yet evaluation noise varies widely across models and benchmarks. Even within the same setting, some candidates require far more evaluation tasks than others to reach a reliable decision.
Motivated by these observations, we propose \textbf{Ruler-SI}, a plug-in validation framework that adaptively allocates evaluation budgets based on observed score differences and evaluation noise. Ruler-SI rejects unpromising candidates early and uses a learned gate to stop comparisons when further evaluation is unlikely to change the decision, reserving more budget for closer comparisons.
Across four optimizers, four benchmarks, and two backbone models, Ruler-SI reduces evaluation tokens by 35\% while achieving test-set gains comparable to those of each optimizer's original validation strategy. At matched budgets, it retains more of the potential performance gains, outperforming fixed-budget evaluation by 21 percentage points and prior statistical tests by at least 31 percentage points.
}

\newcommand{\modelicon}[2][0.84em]{%
  \makebox[0.95em]{\raisebox{\dimexpr0.33em-0.5\height\relax}[0pt][0pt]{\includegraphics[height=#1]{assets/#2.pdf}}}\hspace{0.30em}%
}

\begin{document}
\maketitle
\thispagestyle{firstpage}

\section{Introduction}

\begin{wrapfigure}{R}{0.40\textwidth}
	\vspace{-15pt}
\centering
\includegraphics[width=\linewidth]{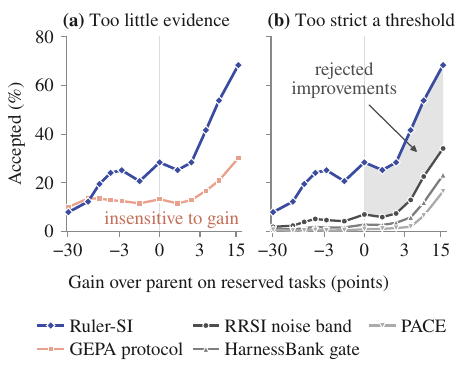}
\vspace{-0.25in}
\caption{\textbf{Existing validation rules fail in opposite directions.}
Acceptance rate against each candidate's gain over its parent, measured on reserved tasks hidden from every validation rule. The horizontal axis is log-scaled beyond $\pm 3$ points. (a) The GEPA protocol, which decides after three tasks, barely separates beneficial from harmful candidates. (b) Statistical gates reject most beneficial candidates under the same budget (shaded).}
\label{fig:failure_modes}
	\vspace{-10pt}
\end{wrapfigure}

Iterative optimization has become a common approach to improving language model agents through revisions to prompts, workflows, and harness code \citep{gepa,metaharness,harnessfix,skillopt}. Validation plays a central role in this process, as each round builds on previously accepted revisions. Accepting a harmful revision can divert subsequent search, while rejecting a useful one can limit further improvement. Therefore, recent work has explored diverse validation mechanisms to guide self-improvement \citep{aflow,rrsi,harnessbank,pace}.

Existing validation strategies make different trade-offs between evaluation cost and decision reliability. Some optimizers evaluate every candidate on the full set of available tasks \citep{metaharness,aflow,rrsi,skillopt}. This spends the entire budget even when a smaller sample would yield the same decision. Others test candidates on only a few tasks to save compute \citep{gepa,harnessfix}. With so little evidence, these rules can accept harmful revisions and overlook genuine improvements, as Figure~\ref{fig:failure_modes}(a) shows. A third approach requires statistically significant evidence of improvement \citep{harnessbank,pace}. While reducing the risk of accepting harmful revisions, such criteria can also reject most beneficial revisions under practical evaluation budgets, as Figure~\ref{fig:failure_modes}b illustrates.

\begin{wrapfigure}{r}{0.42\textwidth}
	\vspace{-15pt}
\centering
\includegraphics[width=\linewidth]{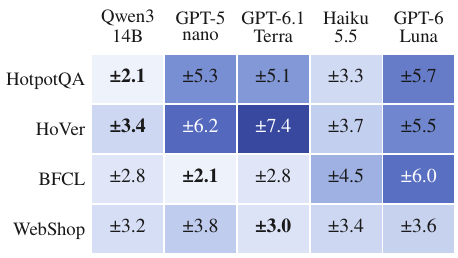}
\vspace{-0.25in}
\caption{\textbf{The same score difference carries different weight across settings.} Each cell shows the 95\% band of score differences between repeated evaluations of an unchanged harness on identical tasks, in points. Darker cells indicate greater evaluation noise. Bold marks the most stable backbone model for each benchmark.}
\label{fig:ruler}
\vspace{-30pt}
\end{wrapfigure}

Two observations help explain these limitations.
\textbf{First, evaluation noise varies widely across settings.}
Figure~\ref{fig:ruler} shows that repeated evaluations of an unchanged agent on identical tasks yield noise bands ranging from $\pm 2.1$ to $\pm 7.4$ points. A four-point gain can therefore signal genuine progress in one setting yet fall within ordinary fluctuations in another.
\textbf{Second, different candidates require different evaluation budgets.}
As Figure~\ref{fig:decision_stability} shows, some candidates can be assessed with far fewer tasks than others. For clearly worse candidates, evaluating just 30 tasks yields the same decision as evaluating all 150 tasks in 95\% of cases. Clearly better candidates require 90 tasks to reach the same level of agreement, while near-neutral candidates require 140.
These observations raise a question:
\emph{How can optimizers adapt evaluation budget to each revision while preserving decision quality?}

To address this question, we propose \textbf{Ruler-SI}, a plug-in validation framework that adaptively allocates evaluation budgets without changing candidate generation. Ruler-SI evaluates candidates in blocks using noise-normalized score differences. It rejects unpromising candidates early and uses a learned gate to stop evaluation when additional tasks are unlikely to change the decision. Saved evaluations are allocated to closer comparisons. Ruler-SI calibrates the stopping threshold using conformal risk control~\citep{angelopoulos2024conformal} to limit expected loss from early stopping. Since candidates are evaluated on different numbers of tasks, Ruler-SI accounts for uncertainty in their estimated gains when selecting the final harness.

Experiments across four optimizers, four benchmarks, and two backbone models assess Ruler-SI at three levels: end-to-end search, final harness selection, and individual validation decisions. In end-to-end search, Ruler-SI reduces evaluation tokens by 35\% while achieving test-set gains comparable to those under each optimizer's original validation rule. When selecting from identical candidate pools, Ruler-SI improves average test performance by 0.52 percentage points over fixed-budget evaluation at matched budgets. In decision replay under matched budgets, Ruler-SI captures 89\% of the available improvement, compared with 68\% for fixed-budget evaluation and 28\%--57\% for prior statistical tests.
\finishwrap

\section{Understanding Validation in Agent Self-Improvement}
\label{sec:motivation}

\Needspace{190pt}

Agent validation involves deciding whether to retain a candidate revision under a limited evaluation budget. At each step, an optimizer compares a candidate harness $H$ with a reference $H_{\mathrm{ref}}$, such as its parent or the current best harness. Evaluating both on task $x_t$ yields a paired score difference $d_t = y_t(H) - y_t(H_{\mathrm{ref}})$, where $y_t(\cdot)$ denotes task performance. After $j$ tasks, the optimizer's original validation rule produces a decision $v_j \in \{0,1\}$ indicating rejection or acceptance.

\subsection{Evaluation Noise Across Settings}
\label{sec:measurement_noise}

An observed score gain can reflect both genuine improvement and random fluctuations. To isolate evaluation noise, the initial harness $H_0$ is evaluated eight times on identical tasks for each combination of five backbone models and four benchmarks. Figure~\ref{fig:ruler} shows substantial variation in evaluation noise across both models and benchmarks. On HotpotQA, the 95\% noise band ranges from $\pm 2.1$ points for Qwen3-14B to $\pm 5.7$ points for GPT-6 Luna. Even for the same model, GPT-5 nano, the noise band ranges from $\pm 2.1$ points on BFCL to $\pm 6.2$ points on HoVer. A fixed score threshold may therefore mistake noise for improvement in one setting and overlook genuine gains in another.

\finishwrap

\Needspace{210pt}
\subsection{Decision Stability Across Candidates}
\label{sec:predictions}

\begin{wrapfigure}{r}{0.43\textwidth}
	\vspace{-15pt}
\centering
\includegraphics[width=\linewidth]{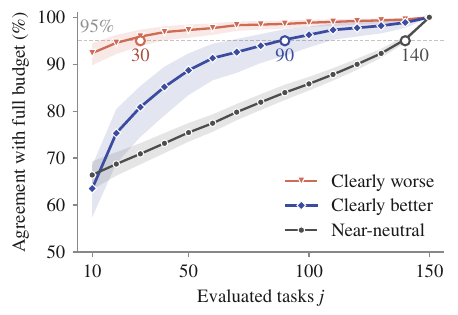}
\vspace{-0.3in}
\caption{\textbf{Validation decisions stabilize at different rates.} Agreement with full-budget decisions over 200 random task orders across six Meta-Harness settings. Candidates are grouped by their performance gains on reserved tasks. Open markers indicate where each group first reaches 95\% agreement.}
\label{fig:decision_stability}
	\vspace{-10pt}
\end{wrapfigure}

Even within the same setting, validation decisions can stabilize at different rates across candidates. To measure decision stability, we compute $P_{\mathrm{agree}}(j)=\Pr(v_j=v_N)$, the probability that the decision after $j$ tasks agrees with the full-budget decision after $N=150$ tasks. Appendix~\ref{sec:app_stability} details the evaluation protocol. Figure~\ref{fig:decision_stability} shows that the number of tasks required to reach 95\% agreement varies nearly fivefold across candidate groups. Decisions on clearly worse candidates reach this level using only 20\% of the available tasks, compared with 60\% for clearly better candidates and 93\% for near-neutral candidates. A uniform evaluation budget can therefore waste computation on comparisons that stabilize early while leaving closer comparisons unresolved.

\textbf{Implications for validation.}
These findings suggest that reliable and efficient validation requires both noise-aware comparisons and adaptive evaluation budgets. The key challenge is to determine, from the task outcomes observed so far, whether further evaluation is likely to change the decision.
\finishwrap

\section{Ruler-SI}
\label{sec:method}

\begin{figure*}[!htbp]
\centering
\includegraphics[width=\textwidth]{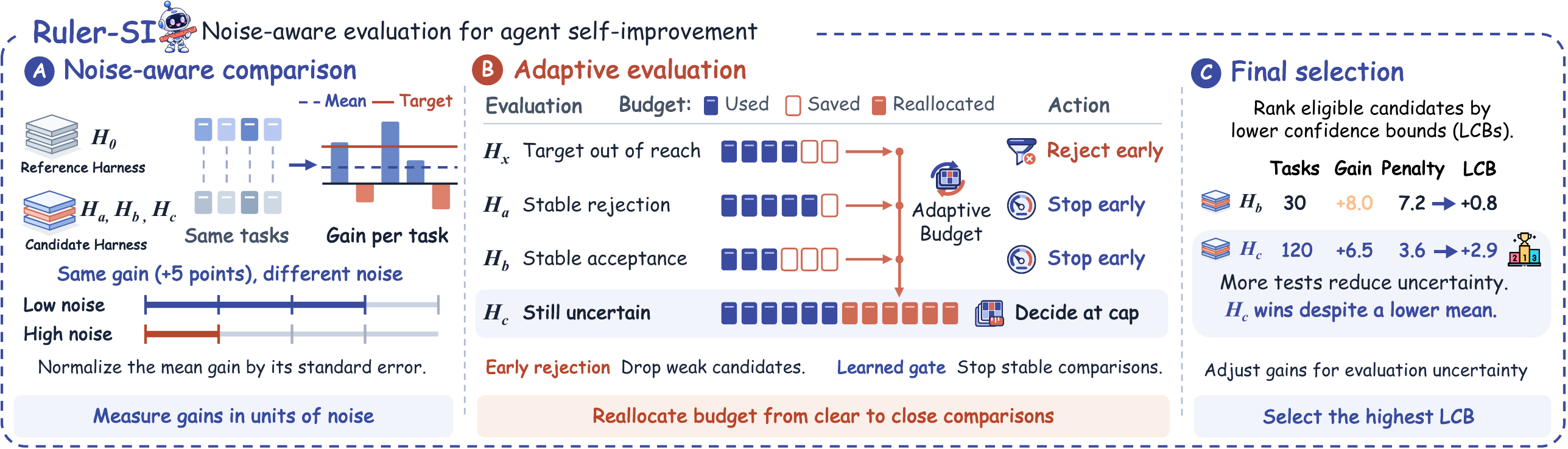}
\caption{(A) Ruler-SI normalizes observed score differences by their estimated standard errors.
(B) During search, Ruler-SI rejects unpromising candidates and stops stable comparisons early, saving evaluation budget for closer comparisons.
(C) After search, Ruler-SI ranks eligible candidates by their lower confidence bounds.}
\label{fig:method}
\end{figure*}

Motivated by the observations in Section~\ref{sec:motivation}, Ruler-SI adapts validation to evaluation noise and candidate-level decision stability while leaving candidate generation unchanged.
Figure~\ref{fig:method} provides an overview of Ruler-SI.
First, Ruler-SI normalizes observed score differences by their estimated standard errors.
Second, it rejects unpromising candidates and stops stable comparisons early, reserving more tasks for closer comparisons.
Finally, it selects the final harness based on both its estimated improvement and the uncertainty of that estimate.

\subsection{Noise-Aware Comparison}
\label{sec:ruler_calibration}

As Section~\ref{sec:measurement_noise} shows, the reliability of an observed gain depends on both evaluation noise and the number of evaluated tasks, Ruler-SI normalizes it by its estimated standard error.
Specifically, Ruler-SI incrementally evaluates each candidate $H$ against its reference harness $H_{\mathrm{ref}}$ on the same tasks.
After $j$ tasks, let $\bar{d}_j$ and $s_j$ denote the sample mean and standard deviation of their paired score differences, respectively.
The normalized score is
\begin{equation}
\label{eq:z_statistic}
z_j = \frac{\bar{d}_j}{s_j/\sqrt{j}}.
\end{equation}
A larger positive $z_j$ indicates a stronger advantage over the reference relative to its uncertainty.
Ruler-SI updates $z_j$ as evaluation proceeds to guide subsequent stopping decisions.

\subsection{Adaptive Evaluation}
\label{sec:in_search_gating}

Since validation decisions stabilize at different rates across candidates, Ruler-SI allocates fewer tasks to clear comparisons and more to uncertain ones.
Specifically, it evaluates each candidate in blocks of $\ell$ tasks up to a budget limit $J$.
After each block, Ruler-SI updates $z_j$ and applies two complementary checks to determine whether further evaluation is necessary.

\textbf{Early rejection.}
The first check aims to avoid spending evaluation tasks on candidates unlikely to achieve a detectable improvement.
When evaluation noise is high or few tasks are available, larger gains are needed to distinguish genuine improvements from random fluctuations.
Ruler-SI therefore sets a target gain $\delta$ based on both the variability of paired score differences and the available evaluation budget.
Under a normal approximation \citep{cohen1988power,card2020power},
\begin{equation}
\label{eq:mdg}
\delta = q_\alpha\frac{\hat{\sigma}_d}{\sqrt{n_E}},
\end{equation}
where $n_E$ is the number of available search tasks and $q_\alpha$ is the normal critical value at significance level $\alpha$.
Ruler-SI estimates the standard deviation $\hat{\sigma}_d$ of paired score differences from the first few candidate comparisons during search without additional evaluations, as detailed in Appendix~\ref{sec:app_protocol}.

An observed gain below $\delta$ may still result from random fluctuations, especially when only a few tasks have been evaluated.
To avoid premature rejection, Ruler-SI adds an uncertainty margin to the observed gain and rejects a candidate only if
\begin{equation}
\label{eq:futility}
\bar{d}_j+c_\beta\frac{s_j}{\sqrt{j}} < \delta,
\qquad n_f \leq j < J,
\end{equation}
where $n_f$ is the minimum number of tasks required for early rejection.
The margin coefficient $c_\beta$ is calibrated across evaluation steps to target an early-rejection probability of $\beta$ for candidates with a true gain of $\delta$, as detailed in Appendix~\ref{sec:app_boundaries}.
Candidates need not exceed $\delta$ to be accepted.

\textbf{Learned stopping gate.}
Early rejection saves evaluations on unpromising candidates.
However, Section~\ref{sec:predictions} shows that decisions on promising candidates can also stabilize well before the evaluation budget is exhausted.
To identify such cases, Ruler-SI uses a logistic regression gate to estimate the probability $\hat{p}_j$ that the current decision $v_j$ agrees with the full-budget decision $v_J$.
The gate is trained using features available after $j$ tasks, including the normalized score $z_j$, the distance to the early-rejection boundary, and the evaluated fraction $j/J$.
Optimizer identities are excluded to facilitate transfer across optimizers.
Appendix~\ref{sec:app_boundaries} details the training procedure. When the predicted probability of a decision reversal satisfies $1-\hat{p}_j\leq\tau$, Ruler-SI stops evaluation and returns the decision $v_j$ under the optimizer's original rule.
Otherwise, evaluation continues to the next block.
If neither check triggers before reaching $J$, Ruler-SI returns $v_J$.

\textbf{Calibrating the stopping threshold.}
A larger $\tau$ allows more comparisons to stop early but may lead to more disagreements with full-budget decisions.
Such disagreements can have different consequences.
For example, rejecting a candidate with a large improvement can be more costly than rejecting one with a small gain.
Ruler-SI therefore assigns greater loss to disagreements involving larger performance gaps,
\begin{equation}
\label{eq:crc_loss}
L(\tau) =
\mathbf{1}\{v_\tau \neq v_J\}
\cdot
\min\!\left(\frac{|\bar{d}_J|}{\delta},\,2\right),
\end{equation}
where $v_\tau$ is the decision produced by the two stopping checks under threshold $\tau$, and $\bar{d}_J$ is the mean paired score difference over $J$ tasks.
The loss is zero when both decisions agree.
Otherwise, it increases with the performance gap relative to $\delta$ and is capped at two. Given this loss, Ruler-SI uses conformal risk control~\citep{angelopoulos2024conformal} to select the largest $\tau$ that satisfies a risk limit $\varepsilon$.
Appendix~\ref{sec:app_boundaries} details the calibration procedure.

\textbf{Shared evaluation budget.}
Both stopping checks return unused evaluations to a shared budget account, initially empty.
Each candidate receives its original evaluation budget of $n_{\mathrm{orig}}$ tasks and can draw additional tasks from the available balance $B$.
Its maximum evaluation budget is
\begin{equation}
\label{eq:budget_cap}
J = \min(n_E,\, n_{\mathrm{orig}}+B).
\end{equation}
When a comparison ends after $j$ tasks, the balance is updated to $B+n_{\mathrm{orig}}-j$.
This allows uncertain comparisons to receive additional evaluation without increasing the overall task budget.

\subsection{Uncertainty-Aware Final Selection}
\label{sec:final_selection}

Since adaptive evaluation assigns different numbers of tasks to candidates, ranking them by mean gain alone can favor candidates with highly uncertain estimates.
Moreover, candidates encountered during search may be evaluated against different reference harnesses.
To make their gains comparable, Ruler-SI uses the initial harness $H_0$ as a common reference for final selection.

Ruler-SI ranks candidates that were not rejected early by the lower confidence bound of their estimated gain over $H_0$,
\begin{equation}
\label{eq:lcb_selection}
\mathrm{LCB}(H)
= \bar{d}(H) - q_\alpha\frac{s(H)}{\sqrt{n(H)}},
\end{equation}
where $\bar{d}(H)$ and $s(H)$ are the mean and standard deviation of paired score differences against $H_0$ over $n(H)$ tasks.
Candidates evaluated on fewer tasks or exhibiting greater variability receive a larger uncertainty penalty.
Consequently, a candidate with a lower mean gain but a more precise estimate can rank higher, as Figure~\ref{fig:method}(C) illustrates.
Ruler-SI selects the candidate with the highest lower confidence bound and retains $H_0$ if no candidate is eligible.

\section{Experiments}
\label{sec:experiments}

The experiments evaluate Ruler-SI at three levels.
Section~\ref{sec:e2e_results} examines whether Ruler-SI reduces evaluation cost while preserving end-to-end search performance.
Section~\ref{sec:deployment_results} evaluates its ability to select the final harness from identical candidate pools.
Section~\ref{sec:main_results} examines how the quality of individual validation decisions varies with evaluation cost.
Finally, Section~\ref{sec:ablation} examines the contribution of each component.

\subsection{Experimental Setup}
\label{sec:exp_protocol}
\textbf{Optimizers, benchmarks, and models.}
Ruler-SI is integrated into four optimizers with different validation strategies.
Meta-Harness \citep{metaharness} and SkillOpt \citep{skillopt} evaluate each candidate on the full search pool.
HarnessFix \citep{harnessfix} evaluates candidate repairs on training tasks followed by a separate validation check, while TextGrad \citep{textgrad} evaluates candidates on a subset of the search pool.
Appendix~\ref{sec:app_optimizers} details each optimizer. The experiments cover four benchmarks spanning multi-hop reasoning with HotpotQA \citep{hotpotqa} and HoVer \citep{hover}, tool calling with BFCL \citep{bfcl}, and interactive shopping with WebShop \citep{webshop}.
Ruler-SI is evaluated on two backbone models, Qwen3-14B \citep{qwen3} and GPT-6 Luna.

\textbf{Baselines.}
Each optimizer's original validation rule serves as the primary baseline.
Ruler-SI is also compared with four validation strategies from prior work.
The GEPA protocol \citep{gepa} checks candidates on three tasks and fully evaluates those that outperform their references.
The RRSI noise band \citep{rrsi} accepts candidates whose gains exceed a noise threshold estimated from repeated evaluations of $H_0$.
The HarnessBank gate \citep{harnessbank} requires statistically significant improvements, while PACE \citep{pace} uses a sequential betting test.
To isolate the benefit of adaptive budget allocation, a fixed-budget baseline applies the original validation rule to the same number of tasks for every candidate.
Appendix~\ref{sec:app_baselines} provides implementation details for all baselines.

\textbf{Evaluation protocol and metrics.}
\emph{End-to-end search} evaluates how validation affects overall search performance by allowing each rule to guide subsequent optimization.
\emph{Final selection} isolates the effect of harness selection by comparing rules on identical candidate pools.
Both experiments report test-set gains over $H_0$ averaged across three seeds. \emph{Decision replay} further evaluates individual acceptance decisions on the same recorded candidate comparisons using reserved tasks.
The primary metric, \emph{gain captured}, measures the average gain retained relative to an oracle that accepts all positive gains.
Recall and false acceptance rate (FAR) measure acceptance rates among significantly better and worse candidates, respectively.

To compare validation quality under equal evaluation budgets, the fixed-budget baseline and three statistical gates are matched to Ruler-SI's task count in final selection and decision replay.
Actual evaluation cost is measured in backbone tokens relative to each optimizer's original validation cost.
Appendix~\ref{sec:app_protocol} and Table~\ref{tab:app_settings} provide further details.

\subsection{End-to-End Search Performance}
\label{sec:e2e_results}

\begingroup
\scriptsize
\setlength{\tabcolsep}{3pt}
\renewcommand{\arraystretch}{0.92}
\begin{xltabular}{\linewidth}{l *{2}{>{\columncolor{gray!8}\centering\arraybackslash}X} *{4}{>{\centering\arraybackslash}X}}
\caption{\textbf{End-to-end search performance.} Test-set gains over the initial harness $H_0$ are reported in percentage points as the mean and standard deviation across two independent runs. Token counts are relative to each optimizer's original validation cost. Bold and underlined values indicate the best and second-best results.}
\label{tab:main}\label{tab:app_e2e}\\
\toprule
 & \multicolumn{2}{c}{Overall} & \multicolumn{4}{c}{Test-set gain per benchmark $\uparrow$} \\
\cmidrule(lr){2-3}\cmidrule(lr){4-7}
Optimizer and validation rule & \multicolumn{1}{c}{Gain $\uparrow$} & \multicolumn{1}{c}{Tokens $\downarrow$} & HotpotQA & HoVer & BFCL & WebShop \\
\midrule
\endfirsthead
\caption[]{End-to-end search performance (continued).}\\
\toprule
 & \multicolumn{2}{c}{Overall} & \multicolumn{4}{c}{Test-set gain per benchmark $\uparrow$} \\
\cmidrule(lr){2-3}\cmidrule(lr){4-7}
Optimizer and validation rule & \multicolumn{1}{c}{Gain $\uparrow$} & \multicolumn{1}{c}{Tokens $\downarrow$} & HotpotQA & HoVer & BFCL & WebShop \\
\midrule
\endhead
\midrule
\multicolumn{7}{r}{\footnotesize Continued on next page}\\
\endfoot
\bottomrule
\endlastfoot
\rowcolor{gray!12}\multicolumn{7}{l}{\modelicon[0.93em]{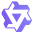}\textit{Qwen3-14B}} \\*
\rowcolor{gray!12}\multicolumn{7}{l}{\textit{All four optimizers}} \\*
Original Validation & \underline{+5.54}{\tiny$\pm$0.5} & 1.00 & +5.1{\tiny$\pm$2.8} & \underline{+6.0}{\tiny$\pm$7.1} & +9.3{\tiny$\pm$4.0} & \underline{+1.8}{\tiny$\pm$4.5} \\
\quad + GEPA protocol \citep{gepa} & +3.60{\tiny$\pm$0.5} & 0.22 & +3.8{\tiny$\pm$3.8} & +4.2{\tiny$\pm$4.2} & +6.3{\tiny$\pm$3.3} & +0.1{\tiny$\pm$0.6} \\
\quad + RRSI noise band \citep{rrsi} & +5.23{\tiny$\pm$0.4} & 1.03 & \textbf{+5.5}{\tiny$\pm$2.5} & +5.1{\tiny$\pm$4.2} & +9.0{\tiny$\pm$4.4} & +1.4{\tiny$\pm$1.9} \\
\quad + HarnessBank gate \citep{harnessbank} & +5.35{\tiny$\pm$0.3} & 1.05 & +5.1{\tiny$\pm$3.9} & +4.6{\tiny$\pm$6.1} & \textbf{+10.6}{\tiny$\pm$3.4} & +1.2{\tiny$\pm$2.9} \\
\quad + PACE \citep{pace} & +3.31{\tiny$\pm$0.3} & 1.04 & +3.4{\tiny$\pm$3.2} & +3.9{\tiny$\pm$5.3} & +4.2{\tiny$\pm$4.5} & +1.7{\tiny$\pm$3.2} \\
\rowcolor{oursrow}\quad \textbf{+ Ruler-SI (ours)} & \textbf{+5.96}{\tiny$\pm$0.6} & 0.65 & \underline{+5.2}{\tiny$\pm$3.1} & \textbf{+6.3}{\tiny$\pm$4.9} & \underline{+9.8}{\tiny$\pm$2.6} & \textbf{+2.4}{\tiny$\pm$4.9} \\
\midrule
Meta-Harness \citep{metaharness} & +8.76{\tiny$\pm$0.3} & 1.00 & +8.0{\tiny$\pm$1.7} & \textbf{+13.6}{\tiny$\pm$0.9} & +7.4{\tiny$\pm$0.4} & +6.1{\tiny$\pm$1.1} \\*
\quad + GEPA protocol \citep{gepa} & +4.60{\tiny$\pm$2.8} & 0.12 & \underline{+8.5}{\tiny$\pm$1.0} & +6.1{\tiny$\pm$5.7} & +4.1{\tiny$\pm$5.8} & $-$0.4{\tiny$\pm$0.5} \\
\quad + RRSI noise band \citep{rrsi} & +6.98{\tiny$\pm$0.6} & 0.96 & +6.3{\tiny$\pm$1.0} & +8.4{\tiny$\pm$0.7} & +8.9{\tiny$\pm$3.5} & +4.2{\tiny$\pm$0.5} \\
\quad + HarnessBank gate \citep{harnessbank} & \textbf{+9.65}{\tiny$\pm$1.2} & 1.00 & \textbf{+8.8}{\tiny$\pm$1.2} & +10.2{\tiny$\pm$0.9} & \textbf{+14.0}{\tiny$\pm$5.5} & +5.7{\tiny$\pm$1.1} \\
\quad + PACE \citep{pace} & +5.76{\tiny$\pm$1.1} & 0.98 & +5.5{\tiny$\pm$2.6} & +6.8{\tiny$\pm$8.6} & +3.9{\tiny$\pm$5.5} & \underline{+6.9}{\tiny$\pm$1.0} \\
\rowcolor{oursrow}\quad \textbf{+ Ruler-SI (ours)} & \underline{+9.62}{\tiny$\pm$0.8} & 0.36 & +7.8{\tiny$\pm$3.1} & \underline{+11.4}{\tiny$\pm$2.4} & \underline{+10.0}{\tiny$\pm$3.0} & \textbf{+9.3}{\tiny$\pm$0.6} \\
\midrule
HarnessFix \citep{harnessfix} & \underline{+2.67}{\tiny$\pm$0.3} & 1.00 & +1.9{\tiny$\pm$2.6} & $-$0.5{\tiny$\pm$0.8} & +5.2{\tiny$\pm$0.6} & \textbf{+4.1}{\tiny$\pm$2.5} \\*
\quad + GEPA protocol \citep{gepa} & +1.70{\tiny$\pm$0.6} & 0.38 & \underline{+2.5}{\tiny$\pm$4.0} & \underline{+0.0}{\tiny$\pm$0.0} & +4.3{\tiny$\pm$1.5} & +0.0{\tiny$\pm$0.0} \\
\quad + RRSI noise band \citep{rrsi} & +2.09{\tiny$\pm$0.8} & 1.13 & \textbf{+2.8}{\tiny$\pm$4.5} & \underline{+0.0}{\tiny$\pm$0.0} & +5.4{\tiny$\pm$7.7} & +0.1{\tiny$\pm$0.2} \\
\quad + HarnessBank gate \citep{harnessbank} & +0.96{\tiny$\pm$0.6} & 1.00 & $-$0.8{\tiny$\pm$1.1} & $-$1.6{\tiny$\pm$4.4} & \textbf{+7.5}{\tiny$\pm$0.5} & $-$1.2{\tiny$\pm$0.6} \\
\quad + PACE \citep{pace} & +0.00{\tiny$\pm$0.0} & 1.28 & +0.0{\tiny$\pm$0.0} & \underline{+0.0}{\tiny$\pm$0.0} & +0.0{\tiny$\pm$0.0} & +0.0{\tiny$\pm$0.0} \\
\rowcolor{oursrow}\quad \textbf{+ Ruler-SI (ours)} & \textbf{+3.33}{\tiny$\pm$1.2} & 0.92 & +2.0{\tiny$\pm$4.1} & \textbf{+1.6}{\tiny$\pm$1.9} & \textbf{+7.5}{\tiny$\pm$0.0} & \underline{+2.2}{\tiny$\pm$1.1} \\
\midrule
TextGrad \citep{textgrad} & +3.88{\tiny$\pm$0.4} & 1.00 & +5.4{\tiny$\pm$1.1} & $-$0.3{\tiny$\pm$4.5} & \textbf{+13.5}{\tiny$\pm$2.8} & $-$3.2{\tiny$\pm$4.5} \\*
\quad + GEPA protocol \citep{gepa} & +3.52{\tiny$\pm$0.1} & 0.19 & +3.3{\tiny$\pm$3.8} & \underline{+3.0}{\tiny$\pm$4.2} & +7.8{\tiny$\pm$0.2} & +0.0{\tiny$\pm$0.0} \\
\quad + RRSI noise band \citep{rrsi} & \textbf{+4.61}{\tiny$\pm$2.4} & 0.91 & \underline{+5.8}{\tiny$\pm$1.7} & \textbf{+3.8}{\tiny$\pm$5.4} & +8.8{\tiny$\pm$2.4} & +0.0{\tiny$\pm$0.0} \\
\quad + HarnessBank gate \citep{harnessbank} & +3.86{\tiny$\pm$0.8} & 0.90 & +5.3{\tiny$\pm$0.5} & +0.0{\tiny$\pm$0.0} & +10.1{\tiny$\pm$2.8} & +0.0{\tiny$\pm$0.0} \\
\quad + PACE \citep{pace} & +2.06{\tiny$\pm$2.9} & 0.82 & +3.4{\tiny$\pm$4.8} & +0.0{\tiny$\pm$0.0} & +4.8{\tiny$\pm$6.8} & +0.0{\tiny$\pm$0.0} \\
\rowcolor{oursrow}\quad \textbf{+ Ruler-SI (ours)} & \underline{+3.90}{\tiny$\pm$0.1} & 0.82 & \textbf{+6.3}{\tiny$\pm$0.8} & +2.2{\tiny$\pm$0.5} & \underline{+10.3}{\tiny$\pm$1.6} & $-$3.2{\tiny$\pm$0.2} \\
\midrule
SkillOpt \citep{skillopt} & +6.84{\tiny$\pm$1.6} & 1.00 & +5.3{\tiny$\pm$2.5} & \textbf{+11.1}{\tiny$\pm$1.3} & +11.0{\tiny$\pm$4.6} & +0.0{\tiny$\pm$2.9} \\*
\quad + GEPA protocol \citep{gepa} & +4.59{\tiny$\pm$0.3} & 0.26 & +0.7{\tiny$\pm$1.0} & +7.8{\tiny$\pm$1.7} & +9.1{\tiny$\pm$1.7} & +0.8{\tiny$\pm$1.1} \\
\quad + RRSI noise band \citep{rrsi} & \textbf{+7.25}{\tiny$\pm$0.8} & 1.08 & \underline{+7.0}{\tiny$\pm$0.1} & +8.2{\tiny$\pm$0.3} & \textbf{+12.8}{\tiny$\pm$1.5} & \underline{+1.1}{\tiny$\pm$1.6} \\
\quad + HarnessBank gate \citep{harnessbank} & +6.94{\tiny$\pm$0.4} & 1.15 & \textbf{+7.2}{\tiny$\pm$0.1} & +9.8{\tiny$\pm$0.6} & +10.6{\tiny$\pm$1.1} & +0.2{\tiny$\pm$0.3} \\
\quad + PACE \citep{pace} & +5.44{\tiny$\pm$0.5} & 1.10 & +4.8{\tiny$\pm$2.7} & +8.9{\tiny$\pm$0.0} & +8.1{\tiny$\pm$0.7} & +0.0{\tiny$\pm$0.0} \\
\rowcolor{oursrow}\quad \textbf{+ Ruler-SI (ours)} & \underline{+7.00}{\tiny$\pm$0.5} & 0.70 & +4.9{\tiny$\pm$1.3} & \underline{+10.2}{\tiny$\pm$0.8} & \underline{+11.6}{\tiny$\pm$4.3} & \textbf{+1.3}{\tiny$\pm$1.7} \\
\midrule
\rowcolor{gray!12}\multicolumn{7}{l}{\modelicon{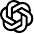}\textit{GPT-6 Luna}} \\*
\rowcolor{gray!12}\multicolumn{7}{l}{\textit{All four optimizers}} \\*
Original Validation & \underline{+6.77}{\tiny$\pm$1.5} & 1.00 & \underline{+18.8}{\tiny$\pm$12.5} & \textbf{+7.0}{\tiny$\pm$7.2} & +0.9{\tiny$\pm$3.2} & +0.4{\tiny$\pm$2.5} \\
\quad + GEPA protocol \citep{gepa} & +4.17{\tiny$\pm$0.2} & 0.34 & +12.6{\tiny$\pm$9.8} & +3.3{\tiny$\pm$4.8} & +0.5{\tiny$\pm$2.4} & +0.3{\tiny$\pm$0.8} \\
\quad + RRSI noise band \citep{rrsi} & +5.22{\tiny$\pm$1.3} & 1.11 & +14.4{\tiny$\pm$10.2} & +5.1{\tiny$\pm$6.4} & \underline{+1.1}{\tiny$\pm$2.6} & +0.2{\tiny$\pm$1.1} \\
\quad + HarnessBank gate \citep{harnessbank} & +4.01{\tiny$\pm$0.1} & 1.02 & +11.3{\tiny$\pm$13.2} & +2.8{\tiny$\pm$6.1} & +0.7{\tiny$\pm$1.2} & \underline{+1.3}{\tiny$\pm$1.9} \\
\quad + PACE \citep{pace} & +4.94{\tiny$\pm$1.4} & 1.07 & +15.3{\tiny$\pm$10.5} & +3.0{\tiny$\pm$7.4} & \underline{+1.1}{\tiny$\pm$3.3} & +0.3{\tiny$\pm$1.6} \\
\rowcolor{oursrow}\quad \textbf{+ Ruler-SI (ours)} & \textbf{+7.79}{\tiny$\pm$0.5} & 0.65 & \textbf{+20.9}{\tiny$\pm$9.0} & \underline{+5.5}{\tiny$\pm$6.8} & \textbf{+2.7}{\tiny$\pm$3.1} & \textbf{+2.1}{\tiny$\pm$1.6} \\
\midrule
Meta-Harness \citep{metaharness} & \underline{+10.81}{\tiny$\pm$2.4} & 1.00 & \textbf{+25.2}{\tiny$\pm$7.4} & \textbf{+17.0}{\tiny$\pm$0.5} & +3.0{\tiny$\pm$0.2} & $-$1.9{\tiny$\pm$2.7} \\*
\quad + GEPA protocol \citep{gepa} & +7.52{\tiny$\pm$2.7} & 0.30 & +19.2{\tiny$\pm$6.1} & +9.3{\tiny$\pm$3.6} & +1.5{\tiny$\pm$1.0} & +0.0{\tiny$\pm$0.0} \\
\quad + RRSI noise band \citep{rrsi} & +10.38{\tiny$\pm$4.9} & 1.09 & +23.1{\tiny$\pm$11.9} & +14.0{\tiny$\pm$3.8} & +3.2{\tiny$\pm$2.0} & +1.3{\tiny$\pm$1.8} \\
\quad + HarnessBank gate \citep{harnessbank} & +8.02{\tiny$\pm$0.1} & 1.02 & +18.9{\tiny$\pm$11.5} & +11.2{\tiny$\pm$8.4} & +0.0{\tiny$\pm$0.0} & \textbf{+2.0}{\tiny$\pm$2.8} \\
\quad + PACE \citep{pace} & +9.49{\tiny$\pm$2.3} & 1.11 & +21.6{\tiny$\pm$13.4} & +12.9{\tiny$\pm$3.5} & \underline{+3.5}{\tiny$\pm$0.8} & +0.0{\tiny$\pm$0.0} \\
\rowcolor{oursrow}\quad \textbf{+ Ruler-SI (ours)} & \textbf{+11.73}{\tiny$\pm$1.0} & 0.44 & \underline{+25.1}{\tiny$\pm$7.0} & \underline{+16.0}{\tiny$\pm$2.0} & \textbf{+4.2}{\tiny$\pm$1.0} & \underline{+1.6}{\tiny$\pm$0.6} \\
\midrule
HarnessFix \citep{harnessfix} & +0.70{\tiny$\pm$1.0} & 1.00 & +0.0{\tiny$\pm$0.0} & \textbf{+3.7}{\tiny$\pm$5.2} & \textbf{+0.0}{\tiny$\pm$0.0} & $-$0.9{\tiny$\pm$1.3} \\*
\quad + GEPA protocol \citep{gepa} & $-$0.74{\tiny$\pm$0.2} & 0.39 & +0.0{\tiny$\pm$0.0} & +0.0{\tiny$\pm$0.0} & $-$3.0{\tiny$\pm$0.9} & \underline{+0.0}{\tiny$\pm$0.0} \\
\quad + RRSI noise band \citep{rrsi} & +1.92{\tiny$\pm$3.1} & 1.16 & +8.3{\tiny$\pm$11.7} & +0.0{\tiny$\pm$0.0} & $-$0.6{\tiny$\pm$0.9} & \underline{+0.0}{\tiny$\pm$0.0} \\
\quad + HarnessBank gate \citep{harnessbank} & +0.00{\tiny$\pm$0.0} & 1.22 & +0.0{\tiny$\pm$0.0} & +0.0{\tiny$\pm$0.0} & \textbf{+0.0}{\tiny$\pm$0.0} & \underline{+0.0}{\tiny$\pm$0.0} \\
\quad + PACE \citep{pace} & \underline{+2.32}{\tiny$\pm$3.4} & 1.22 & \textbf{+10.5}{\tiny$\pm$14.8} & +0.0{\tiny$\pm$0.0} & $-$1.2{\tiny$\pm$1.3} & \underline{+0.0}{\tiny$\pm$0.0} \\
\rowcolor{oursrow}\quad \textbf{+ Ruler-SI (ours)} & \textbf{+2.90}{\tiny$\pm$0.7} & 0.94 & \underline{+8.4}{\tiny$\pm$1.2} & \underline{+2.9}{\tiny$\pm$4.1} & $-$0.8{\tiny$\pm$0.9} & \textbf{+1.1}{\tiny$\pm$0.7} \\
\midrule
TextGrad \citep{textgrad} & \underline{+6.88}{\tiny$\pm$0.2} & 1.00 & \underline{+26.6}{\tiny$\pm$2.2} & \underline{+2.4}{\tiny$\pm$3.4} & $-$3.5{\tiny$\pm$0.8} & \textbf{+1.9}{\tiny$\pm$2.7} \\*
\quad + GEPA protocol \citep{gepa} & +3.41{\tiny$\pm$2.6} & 0.16 & +8.9{\tiny$\pm$3.1} & \textbf{+3.9}{\tiny$\pm$5.4} & \underline{+0.9}{\tiny$\pm$1.8} & +0.0{\tiny$\pm$0.0} \\
\quad + RRSI noise band \citep{rrsi} & +3.88{\tiny$\pm$0.3} & 1.03 & +16.9{\tiny$\pm$3.2} & +0.0{\tiny$\pm$0.0} & $-$1.4{\tiny$\pm$2.2} & +0.0{\tiny$\pm$0.0} \\
\quad + HarnessBank gate \citep{harnessbank} & +3.64{\tiny$\pm$5.1} & 0.95 & +14.6{\tiny$\pm$20.6} & +0.0{\tiny$\pm$0.0} & +0.0{\tiny$\pm$0.0} & +0.0{\tiny$\pm$0.0} \\
\quad + PACE \citep{pace} & +4.98{\tiny$\pm$0.5} & 0.89 & +19.9{\tiny$\pm$2.2} & +0.0{\tiny$\pm$0.0} & +0.0{\tiny$\pm$0.0} & +0.0{\tiny$\pm$0.0} \\
\rowcolor{oursrow}\quad \textbf{+ Ruler-SI (ours)} & \textbf{+8.20}{\tiny$\pm$0.8} & 0.58 & \textbf{+29.4}{\tiny$\pm$2.5} & +0.2{\tiny$\pm$0.3} & \textbf{+1.5}{\tiny$\pm$3.3} & \underline{+1.7}{\tiny$\pm$2.5} \\
\midrule
SkillOpt \citep{skillopt} & \textbf{+8.68}{\tiny$\pm$4.3} & 1.00 & \textbf{+23.3}{\tiny$\pm$9.3} & \underline{+4.7}{\tiny$\pm$6.7} & \underline{+4.0}{\tiny$\pm$1.7} & +2.6{\tiny$\pm$0.6} \\*
\quad + GEPA protocol \citep{gepa} & +6.48{\tiny$\pm$0.5} & 0.41 & \underline{+22.4}{\tiny$\pm$1.2} & +0.0{\tiny$\pm$0.0} & +2.4{\tiny$\pm$0.8} & +1.1{\tiny$\pm$1.6} \\
\quad + RRSI noise band \citep{rrsi} & +4.68{\tiny$\pm$3.2} & 1.14 & +9.5{\tiny$\pm$12.3} & \textbf{+6.4}{\tiny$\pm$2.0} & +3.4{\tiny$\pm$0.6} & $-$0.6{\tiny$\pm$0.8} \\
\quad + HarnessBank gate \citep{harnessbank} & +4.37{\tiny$\pm$4.6} & 1.00 & +11.6{\tiny$\pm$16.4} & +0.0{\tiny$\pm$0.0} & +2.6{\tiny$\pm$0.5} & \underline{+3.3}{\tiny$\pm$1.7} \\
\quad + PACE \citep{pace} & +2.98{\tiny$\pm$6.2} & 1.07 & +9.4{\tiny$\pm$11.6} & $-$1.0{\tiny$\pm$10.3} & +2.3{\tiny$\pm$6.7} & +1.3{\tiny$\pm$4.0} \\
\rowcolor{oursrow}\quad \textbf{+ Ruler-SI (ours)} & \underline{+8.35}{\tiny$\pm$2.6} & 0.74 & +20.5{\tiny$\pm$3.8} & +3.1{\tiny$\pm$2.1} & \textbf{+5.7}{\tiny$\pm$2.2} & \textbf{+4.1}{\tiny$\pm$0.5} \\
\end{xltabular}
\endgroup

\textbf{Lower evaluation cost with comparable gains.}
As Table~\ref{tab:main} shows, Ruler-SI reduces evaluation tokens by 35\% on both backbone models while maintaining test-set gains comparable to those under original validation. Although Ruler-SI uses the same stopping gate and threshold across all settings, token savings range from 6\% to 64\%. This variation reflects differences in how much evaluation each optimizer performs after a decision has stabilized. Meta-Harness evaluates every candidate on the full search pool, leaving substantial room for early stopping. HarnessFix uses a smaller budget and retains a separate validation check that Ruler-SI leaves unchanged. These results suggest that Ruler-SI adapts to different validation budgets without optimizer-specific tuning.

\Needspace{230pt}
\begin{wrapfigure}{r}{0.48\textwidth}
	\vspace{-15pt}
\centering
\includegraphics[width=\linewidth]{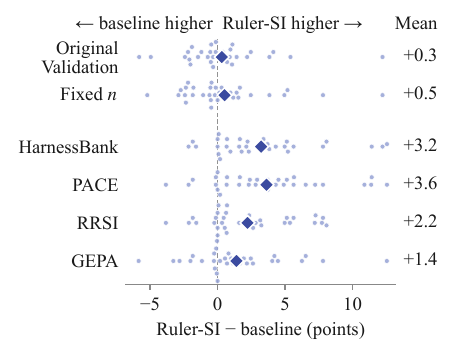}
	\vspace{-.25in}
\caption{\textbf{Deployed gain on identical candidates.} Each circle shows Ruler-SI's test accuracy minus that of each baseline in one setting (backbone, optimizer, benchmark), averaged over two runs. Diamonds indicate the mean across settings. Table~\ref{tab:deployed} reports exact accuracies.}
\vspace{-10pt}
\label{fig:deployed}
\end{wrapfigure}

\textbf{Existing validation rules face different limitations.}
Averaged across both backbones, Ruler-SI outperforms the three statistical gates by 1.7--2.8 points while using fewer evaluation tokens.
Although strict acceptance criteria reduce the risk of accepting harmful revisions, they can also exclude beneficial revisions whose gains are difficult to establish statistically under practical evaluation budgets.
Consequently, the three statistical gates retain $H_0$ in 31\%--47\% of runs, compared with 20\% for original validation and 5\% for Ruler-SI. Conversely, the GEPA protocol uses the fewest evaluation tokens but yields lower test-set gains.
Evaluating candidates on only three tasks makes acceptance decisions highly sensitive to individual task outcomes.
As Figure~\ref{fig:failure_modes}a shows, acceptance rates vary little with candidate quality, limiting the optimizer's ability to distinguish beneficial revisions from harmful ones.
Ruler-SI addresses both limitations by allocating more tasks to uncertain comparisons without requiring statistical significance for acceptance.

\finishwrap
\Needspace{60pt}
\subsection{Final Selection on Identical Candidates}
\label{sec:deployment_results}

To isolate final selection from differences in candidate generation, all validation rules select from identical candidate pools generated using original validation. Figure~\ref{fig:deployed} shows that Ruler-SI performs comparably to original validation and improves average test performance by 0.52 percentage points over fixed-budget evaluation at matched budgets. The largest performance gaps occur against the three statistical gates, as detailed in Table~\ref{tab:deployed}. Despite having access to the same candidates, the statistical gates retain $H_0$ in 45\%--69\% of runs, compared with only 11\% for Ruler-SI. In 70\% of runs, Ruler-SI selects a harness that significantly outperforms $H_0$. These results suggest that strict acceptance criteria can exclude beneficial revisions already present in the candidate pool. Ruler-SI preserves the optimizer's original acceptance rule for unresolved comparisons and accounts for differences in evaluation uncertainty through lower confidence bounds during final selection.

\finishwrap

\Needspace{60pt}
\subsection{Decision Quality and Cost}
\label{sec:main_results}

\Needspace{220pt}
\begin{wraptable}{r}{0.54\textwidth}
	\vspace{-15pt}
\centering
\footnotesize
\setlength{\tabcolsep}{2.5pt}
\caption{\textbf{Decision replay and ablations}, pooled over optimizers and backbone models. Rates are in percent; FAR is the false-acceptance rate. Replacement gates take their threshold from the same risk control. $^\dagger$Matched budget. $^\ddagger$Own budget.}
\label{tab:rules}
\begin{tabularx}{\linewidth}{>{\raggedright\arraybackslash}X cccc}
\toprule
 & Gain & & & \\
Rule & captured $\uparrow$ & Recall $\uparrow$ & FAR $\downarrow$ & Cost $\downarrow$ \\
\midrule
\rowcolor{gray!12}\multicolumn{5}{l}{\textit{Validation rules}} \\
Original Validation & 87 & 87.1 & 8.3 & 1.00$\times$ \\
Fixed sample$^\dagger$ & 68 & 83.8 & 10.4 & 0.55$\times$ \\
HarnessBank gate$^\dagger$ & 40 & 34.3 & 0.4 & 0.55$\times$ \\
PACE$^\dagger$ & 28 & 24.2 & 0.1 & 0.55$\times$ \\
RRSI noise band$^\dagger$ & 57 & 49.3 & 1.0 & 0.55$\times$ \\
GEPA protocol$^\ddagger$ & 7 & 31.9 & 9.1 & 0.18$\times$ \\
\rowcolor{oursrow}\textbf{Ruler-SI (ours)} & 89 & 82.3 & 6.2 & 0.55$\times$ \\
\midrule
\rowcolor{gray!12}\multicolumn{5}{l}{\textit{Ruler-SI without}} \\
\quad learned stop gate & 91 & 84.0 & 6.6 & 0.71$\times$ \\
\quad early rejection & 88 & 84.0 & 7.0 & 0.59$\times$ \\
\quad budget account & 87 & 82.1 & 6.6 & 0.54$\times$ \\
\midrule
\rowcolor{gray!12}\multicolumn{5}{l}{\textit{Learned stop gate replaced by}} \\
\quad paired $z$-test & 86 & 84.3 & 7.7 & 0.58$\times$ \\
\bottomrule
\end{tabularx}
	\vspace{-10pt}
\end{wraptable}

\textbf{Reliable decisions at lower cost.}
As Table~\ref{tab:rules} shows, Ruler-SI captures 89\% of the available improvement at 55\% of the original validation cost. Original validation captures 87\%.
At matched budgets, Ruler-SI outperforms fixed-budget evaluation by 21 percentage points and prior statistical gates by at least 31 percentage points.
These differences reflect the trade-off between retaining beneficial revisions and rejecting harmful ones.
Fixed-budget evaluation accepts more harmful revisions, whereas statistical gates reject more than half of the significantly better candidates.
By allocating tasks to uncertain comparisons without requiring statistical significance for acceptance, Ruler-SI maintains high recall while reducing false acceptance relative to fixed-budget evaluation.

\begin{figure*}[!t]
\centering
\includegraphics[width=\textwidth]{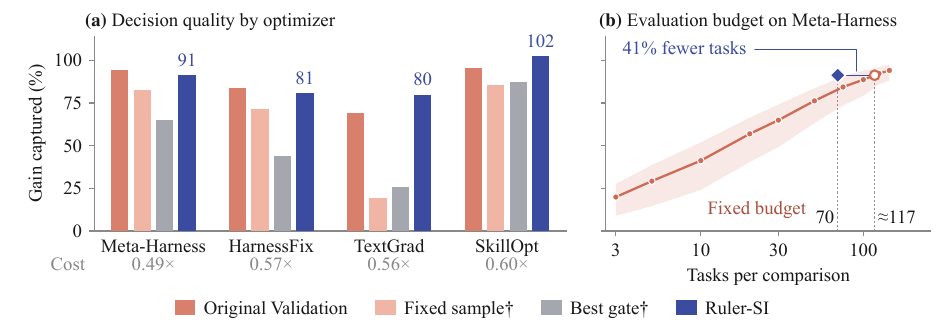}
\vspace{-0.3in}
\caption{\textbf{Decision quality and evaluation cost.} (a) Gain captured by optimizer. Original Validation uses each optimizer's own budget. Only the fixed sample and the best statistical gate ($^\dagger$) are matched to Ruler-SI's total task count. Cost is Ruler-SI's token usage relative to Original Validation. (b) On Meta-Harness, Ruler-SI (diamond) uses about 41\% fewer tasks per comparison than fixed-budget validation to capture the same gain.}
\label{fig:s4_value}
\end{figure*}

\textbf{Benefits of adaptive allocation.}
Figure~\ref{fig:s4_value}(a) shows that Ruler-SI outperforms both fixed-budget evaluation and the strongest statistical gate across all four optimizers at matched task budgets.
The benefits of adaptive allocation depend on the optimizer's original evaluation budget.
When the budget covers the entire search pool, early stopping avoids spending additional evaluations on comparisons whose decisions have already stabilized.
On Meta-Harness, this reduces the average number of tasks needed to reach comparable decision quality from approximately 117 to 70, as Figure~\ref{fig:s4_value}(b) shows.
When the original budget covers only part of the search pool, uncertain comparisons can benefit from additional evaluation.
On TextGrad, reallocating saved tasks to these comparisons increases gain captured from 69\% under original validation to 80\%.

\finishwrap

\subsection{Ablation Study}
\label{sec:ablation}

\textbf{Complementary roles of adaptive evaluation.}
Table~\ref{tab:rules} shows that removing the learned stopping gate increases evaluation cost from 55\% to 71\% of the original validation cost while improving gain captured by only two percentage points.
This suggests that further evaluation offers limited benefits once decisions stabilize.
Removing early rejection increases both evaluation cost and FAR, indicating that early rejection also helps prevent harmful revisions from being accepted.
Disabling budget sharing reduces gain captured with little change in overall cost, highlighting the benefit of reallocating saved evaluations to uncertain comparisons.

\textbf{Learned versus statistical stopping.}
To examine whether simpler stopping rules suffice, the learned gate is replaced with a paired $z$-test or a raw score-difference threshold, both calibrated under the same risk limit.
The paired $z$-test increases FAR from 6.2\% to 7.7\%, while the raw score-difference threshold requires more evaluation tokens, as Figure~\ref{fig:gate_cost} shows.
The learned gate considers both the normalized score and the evaluation progress, allowing it to distinguish comparisons with similar observed gains but different probabilities of decision reversal across evaluation stages.

\subsection{Additional Analyses}
\label{sec:what_limits}

Appendix~\ref{sec:app_leads} shows that larger normalized
gains during search are more likely to translate into
test-set improvements.
However, even among deployed revisions with normalized scores between one and two, most significantly outperform $H_0$, highlighting the limitations of strict acceptance thresholds.
Appendix~\ref{sec:app_risk} further shows that the observed
early-stopping loss remains below the prescribed risk
limit across all evaluation groups, including held-out
optimizers.
Additional analyses of candidate gains and individual
validation decisions appear in
Appendices~\ref{sec:app_limits} and~\ref{sec:app_cases},
respectively.

\section{Related Work}
\label{sec:related_work}
\textbf{Self-improving agents.}
Recent work improves language model agents through
iterative optimization of prompts, skills, and harness
code \citep{textgrad,skillopt,metaharness,harnessfix}.
These methods primarily focus on candidate generation,
while often relying on fixed evaluation budgets.
Ruler-SI complements existing optimizers by adapting
validation without modifying candidate generation.

\textbf{Adaptive evaluation.}
Racing and bandit methods allocate evaluation budgets
across competing candidates
\citep{successivehalving,hyperband}, while efficient
language model evaluation reduces the number of tasks
needed to estimate benchmark performance
\citep{tinybenchmarks,celeus}.
Recent work also reduces validation costs by selecting
tasks relevant to each revision \citep{harnesslens}.
Ruler-SI addresses a complementary problem of determining
how many tasks each candidate--reference comparison
requires during iterative self-improvement.

\textbf{Evaluation noise and statistical validation.}
Evaluation noise can obscure genuine improvements \citep{card2020power,madaan2024variance}. Recent validation methods use statistical tests to control false acceptance \citep{harnessbank,pace}. However, strict acceptance criteria can exclude modest but genuine improvements under limited evaluation budgets. A concurrent study, the Resolution Hypothesis \citep{zeng2026resolution}, shows that evaluation noise limits the ability of self-improving agents to identify beneficial revisions. Ruler-SI further examines how quickly validation decisions stabilize across candidates and uses these findings to adaptively allocate evaluation tasks according to decision stability. Appendix~\ref{sec:app_related} provides an extended discussion of related work.

\section{Conclusion}
\label{sec:conclusion}
This work examines the role of evaluation noise in
agent self-improvement.
Evaluation noise varies substantially across models
and benchmarks, while validation decisions stabilize
at different rates across candidates.
Motivated by these findings, Ruler-SI normalizes
observed score differences and adaptively allocates
evaluation tasks according to decision stability.
Across four optimizers, four benchmarks, and two
backbone models, Ruler-SI reduces evaluation tokens
by 35\% in end-to-end search while maintaining
comparable test-set performance.
At matched evaluation budgets, it
outperforms fixed-budget evaluation and prior
statistical validation methods in decision replay.

\FloatBarrier
\section*{Limitations}

The effectiveness of Ruler-SI depends on the underlying optimizer and evaluation setting.
Optimizers with small evaluation budgets may offer less room for computational savings.
Although Ruler-SI is evaluated across multiple optimizers, benchmarks, and backbone models, its applicability to domains with different evaluation noise patterns remains to be explored.
Furthermore, Ruler-SI focuses on validation while leaving candidate generation unchanged.
The overall improvement is therefore constrained by the quality of proposed revisions.
Future work could explore the joint optimization of candidate generation and validation.

\bibliographystyle{plainnat}
\bibliography{references}

\par\vspace{1em}
\Needspace{90pt}
\appendix
\section{Extended Related Work}
\label{sec:app_related}

\textbf{Self-improving agents.}
Early work on language model optimization explores prompt search and mutation \citep{opro,promptbreeder}, textual gradients \citep{textgrad}, and module optimization in declarative pipelines \citep{dspy,mipro}.
Recent studies extend optimization to complete agent harnesses, including code, tools, skills, and control logic \citep{stop,godelagent,gao2025survey}.
Candidate generation strategies include evolutionary search over code \citep{metaharness,adas,dgm}, failure diagnosis \citep{harnessfix,ahe}, reflective skill learning \citep{skillopt}, modular component evolution \citep{modularrsi},
and workflow search \citep{aflow}. Other approaches improve agents through experience-driven
procedural refinement \citep{ma2026proplay} or history-guided
trajectory collection for agent training \citep{li2026swe}.
Despite these differences, many methods rely on fixed evaluation budgets or acceptance criteria. Ruler-SI complements them by adapting
validation while leaving generation unchanged.

\textbf{Racing and sequential testing.}
Classical racing and bandit methods allocate evaluation resources among competing configurations by progressively eliminating weaker candidates
\citep{maron1994hoeffding,birattari2002racing,
successivehalving,hyperband,asha}.
In agent self-improvement, candidates are generated throughout the search, and each acceptance decision can influence subsequent proposals.
This creates a need to determine how much evaluation each candidate requires as it arrives. Sequential testing provides a statistical framework
for making decisions as observations accumulate
\citep{wald1945,obrien1979,jennison2000,
howard2021cs,ramdas2023savi}.
Recent work applies statistical validation to agent
self-improvement.
PACE \citep{pace} uses an anytime-valid sequential test
to control false acceptance, while HarnessBank
\citep{harnessbank} uses a paired significance test
to accept candidate revisions.
Under limited evaluation budgets, such requirements
can exclude modest improvements. Ruler-SI separates the decision to stop evaluation
from the requirement to establish statistical significance.
Its learned gate estimates whether further evaluation
would change the optimizer's decision, while conformal
risk control limits the expected loss from early stopping.

\textbf{Efficient language model evaluation.}
Prior work reduces benchmark evaluation costs through representative task subsets, adaptive task selection, and sequential estimation \citep{tinybenchmarks,cereval,celeus}. These methods primarily aim to estimate model performance using fewer tasks. In agent self-improvement, HarnessLens \citep{harnesslens} reduces verification costs by selecting tasks relevant to each candidate modification. Related work on adaptive test-time computation also explores when additional computation can improve agent decisions \citep{li2026dial}. Ruler-SI applies adaptive allocation to candidate validation, determining how many tasks each comparison requires based on observed uncertainty and decision stability.

\textbf{Evaluation noise.}
Evaluation noise can make it difficult to distinguish genuine improvements from random fluctuations
\citep{dror2018hitchhiker,card2020power,bouthillier2021variance,agarwal2021precipice}.
In language model evaluation, such variability can arise from decoding randomness, prompt phrasing, and the choice of evaluation tasks
\citep{madaan2024variance,miller2024errorbars}.
This problem is particularly important in agent self-improvement, where each validation decision can influence subsequent optimization.
A concurrent study, the Resolution Hypothesis \citep{zeng2026resolution}, shows that noisy evaluations can lead to selection errors that accumulate across optimization rounds.
Ruler-SI further examines how validation decisions stabilize as more tasks are evaluated and uses this observation to adapt the evaluation budget to each candidate.

\section{Experimental Details}
\label{sec:app_details}

\subsection{Optimizers}
\label{sec:app_optimizers}

Ruler-SI is integrated into four optimizers while preserving their candidate generation and parent selection procedures.
For each candidate, Ruler-SI adaptively determines the number of evaluation tasks and applies the stopping rules in Section~\ref{sec:in_search_gating}.
The optimizer's original evaluation budget determines the initial task allocation.
Final harness selection follows Section~\ref{sec:final_selection}.

\textbf{Meta-Harness.}
Meta-Harness \citep{metaharness} uses the code, scores, and execution traces of previous candidates to generate
new harnesses. Each candidate is evaluated on the full search pool
of 300 tasks, or 248 tasks on BFCL, and accepted
if it outperforms its reference.
The original rule selects the harness with the highest
evaluation score. Ruler-SI evaluates each comparison incrementally and can stop before exhausting the search pool.

\textbf{HarnessFix.}
HarnessFix \citep{harnessfix} diagnoses failures of the current harness and uses a coding agent to propose repairs.
Each repair is first evaluated on a training split of 90 tasks and subsequently verified on a separate validation split of 45 tasks, allowing at most two regressions.
The original rule selects the retained harness with the most validation successes.
Ruler-SI adaptively allocates evaluations in the first stage while preserving the second-stage validation check.

\textbf{TextGrad.}
TextGrad \citep{textgrad} iteratively updates prompts
using textual gradients derived from three tasks sampled from a separate feedback set.
Each updated prompt is evaluated on 100 validation tasks and retained if its mean score matches or exceeds that of the current best version.
The original rule returns the last retained version.
Ruler-SI uses the same initial budget and allows uncertain comparisons to draw additional tasks from the remaining search pool.

\textbf{SkillOpt.}
SkillOpt \citep{skillopt} iteratively refines a natural-language skill included in the system prompt.
Starting from an empty skill, it reflects on execution trajectories from a separate feedback set and proposes an updated skill.
Each candidate is kept only if it beats the current best skill on the full search pool.
A final comparison decides whether the last proposed skill replaces the current best.
Ruler-SI applies adaptive evaluation to both intermediate and final comparisons.

\subsection{Baselines}
\label{sec:app_baselines}

Ruler-SI is compared with each optimizer's original validation rule, four validation strategies adapted from prior work, and a fixed-budget baseline.
The following describes how each strategy is integrated into the evaluated optimizers.

\textbf{Budget matching.}
In end-to-end search, each baseline uses its original evaluation budget.
For final selection and decision replay, the fixed-budget baseline and the three statistical gates are matched to Ruler-SI's total task count.
The GEPA protocol retains its original budget throughout.
HarnessBank and PACE use $\alpha=0.05$.

\textbf{Original validation.}
Each optimizer follows its original acceptance and final selection procedures described in Appendix~\ref{sec:app_optimizers}.
Its token usage is the reference for relative evaluation cost.

\textbf{GEPA protocol.}
Following GEPA \citep{gepa}, each candidate is first evaluated on three tasks.
Candidates whose total score exceeds that of their reference are evaluated on the remaining tasks in the optimizer's original evaluation set.
The retained candidate with the highest full-evaluation score is deployed.
If none outperforms $H_0$, the initial harness is retained.

\textbf{RRSI noise band.}
Following RRSI \citep{rrsi}, a candidate is accepted when its cumulative gain $\sum_t d_t$ exceeds a noise threshold estimated from repeated evaluations
of $H_0$.
The threshold is twice the standard deviation of score differences between repeated evaluations on identical tasks.
The last accepted candidate is deployed.

\textbf{HarnessBank gate.}
Following HarnessBank \citep{harnessbank}, a candidate is accepted when its paired statistic satisfies $\sqrt{n}\bar{d}/s_d \geq q_\alpha$, where $\bar{d}$
and $s_d$ are the mean and standard deviation
of paired score differences over $n$ tasks.
Final selection applies the optimizer's original selection rule to accepted candidates.

\textbf{PACE.}
PACE \citep{pace} applies a sequential betting test to tasks on which the candidate and reference differ.
The betting score starts at one and is multiplied by $1+\lambda$ after each win and $1-\lambda$ after each loss, with $\lambda=0.5$.
A candidate is accepted when the score reaches $1/\alpha$ and rejected if the evaluation budget is exhausted without reaching this threshold.
The last accepted candidate is deployed.

\textbf{Fixed-budget evaluation.}
This baseline applies the optimizer's original validation rule to the same number of tasks per candidate.
The sample size is chosen to match Ruler-SI's total task budget across comparisons.
Final selection applies the optimizer's original selection rule to accepted candidates.

\subsection{Protocol and Metrics}
\label{sec:app_protocol}

\textbf{Backbone models.}
The main experiments use Qwen3-14B and GPT-6 Luna, which exhibit different levels of evaluation noise.

\textbf{End-to-end search.}
Each validation rule independently guides the optimization process, allowing candidate pools to differ across methods.
For each setting, two independent search runs are conducted per validation rule.
The final harness from each run is evaluated on unseen test tasks using three random seeds.

\textbf{Final selection.}
All validation rules select from identical candidate pools recorded during searches with original validation.
Each rule applies its own acceptance and final selection procedures without generating additional candidates.
The selected harnesses are evaluated on the same unseen test tasks.

\textbf{Decision replay.}
Each search run is replayed under 200 random task
orders shared across validation rules.
A separate set of reserved tasks is hidden from all rules and used to evaluate their decisions.
For Meta-Harness and SkillOpt, the search pool is evenly divided into evaluation and reserved tasks.
For TextGrad, each comparison starts with 100 validation tasks and can use up to half of the remaining tasks, with the other half reserved.
For HarnessFix, decisions use 90 training tasks and are evaluated on 45 validation tasks. Reserved outcomes are available for 46\% of HarnessFix comparisons because failed retries do not always reach validation.

\textbf{Decision metrics.}
A candidate is classified as significantly better or worse than its reference when the paired $t$-statistic on reserved tasks is at least $2$ or at most $-2$,
respectively.
Recall and false acceptance rate (FAR) measure the proportions of significantly better and worse candidates accepted by each rule.
Recall is omitted for HarnessFix because too few candidates are labeled positive.

Decision value is the average reserved-task gain across comparisons, with rejected candidates contributing zero.
Gain captured is the ratio of a rule's decision value to that of an oracle that accepts candidates with positive reserved-task gains.
To reduce selection bias, reserved tasks are divided into two halves.
The oracle combines the evaluation tasks with one half of the reserved tasks to determine acceptance, while the other half measures decision value.
The two halves then exchange roles, and the results are averaged.
Because the oracle is evaluated on held-out tasks, its decision value is an empirical reference rather than an upper bound.
Gain captured can therefore exceed 100\%.

\textbf{Evaluation cost.}
Evaluation cost is measured in backbone tokens relative to each optimizer's original validation cost.
Decision replay counts tokens for the tasks evaluated by each rule.
End-to-end search counts tokens spent evaluating candidate revisions, excluding evaluations of $H_0$.
Aggregate cost is the ratio of total evaluation tokens across settings.

\textbf{Online noise estimation.}
Ruler-SI estimates $\hat{\sigma}_d$ from task outcomes already collected during search.
Specifically, it pools the paired score differences from the first ten tasks of each of the first three candidate comparisons.
Until three comparisons are available, the estimate uses all comparisons observed so far, including the current one.
The estimate remains fixed for the rest of the search.
When all pooled differences are identical, $\hat{\sigma}_d=0$ and $\delta=0$.
In this case, early rejection requires $\bar{d}_j+c_\beta s_j/\sqrt{j}<0$.

The same estimation procedure is used in end-to-end search, final selection, and decision replay.
Table~\ref{tab:noise_scale} examines sensitivity to the number of initial comparisons.
Each comparison uses one evaluation of its reference harness.
The eight repeated evaluations of $H_0$ are used only for the noise analysis in
Section~\ref{sec:measurement_noise} and the RRSI baseline.

\textbf{Training and calibration.}
The stopping gate is trained on Meta-Harness and HarnessFix runs with GPT-6 Luna.
The stopping threshold $\tau$ is calibrated on 31 separate Qwen3-14B runs of the same optimizers.
TextGrad and SkillOpt are held out from both training and calibration.
All end-to-end search runs are separate from the training and calibration runs.
The gate and threshold remain fixed throughout end-to-end evaluation. Appendix~\ref{sec:app_boundaries} provides implementation details.

\textbf{Test sets.}
Test evaluation uses 1{,}000 tasks each on HotpotQA and HoVer, 500 on WebShop, and 248 on BFCL.
Each selected harness is evaluated over three random seeds and compared with $H_0$ on identical test tasks.
Significance is tested on paired task-level outcomes at $\alpha=0.05$.

\subsection{Stopping Rules and Calibration}
\label{sec:app_boundaries}

\textbf{Evaluation schedule and budget.}
Ruler-SI evaluates each candidate in blocks of $\ell=10$ tasks up to the budget limit $J$. The initial budget $n_{\mathrm{orig}}$ follows the optimizer's original evaluation procedure. It covers the full search pool for Meta-Harness and SkillOpt, the 90-task training split for HarnessFix, and 100 validation tasks for TextGrad. Each comparison starts with the optimizer's original task sample and can extend to more tasks when the shared budget permits. Unused evaluations return to the shared budget pool. In decision replay, only TextGrad can exceed its original budget, since the other optimizers use all available evaluation tasks.

\textbf{Early rejection.}
\label{sec:case_futility}
Ruler-SI computes the target gain $\delta$ using Equation~\eqref{eq:mdg} and the online noise estimate described in Appendix~\ref{sec:app_protocol}. Across model--benchmark settings, the average target gain ranges from 3.7 to 6.4 points. Starting from $n_f=30$ tasks, Ruler-SI applies the early-rejection condition in Equation~\eqref{eq:futility} after each evaluation block before reaching $J$.

Repeated checks increase the chance of prematurely rejecting a candidate. To account for this effect, Ruler-SI calibrates the margin coefficient $c_\beta$ through Monte Carlo simulation of Gaussian random walks, without additional model evaluations. For a candidate with a true gain of $\delta$, the standardized difference between its observed gain and the target is approximated by
\begin{equation}
Z_j = \frac{1}{\sqrt{j}}\sum_{t=1}^{j}\xi_t,
\qquad \xi_t \overset{\mathrm{i.i.d.}}{\sim} \mathcal{N}(0,1).
\end{equation}
Ruler-SI selects the smallest $c_\beta$ for which the estimated probability of $Z_j$ falling below $-c_\beta$ at any scheduled check is at most $\beta=0.1$. The simulation also includes checks before $n_f$ and at $J$, making the resulting margin conservative. For example, $c_\beta=2.14$ when $J=300$. Appendix~\ref{sec:case_futility_box} illustrates how early rejection works in practice.

\Needspace{180pt}
\begin{wraptable}{r}{0.52\textwidth}
	\vspace{-7pt}
\centering
\footnotesize
\setlength{\tabcolsep}{4pt}
\caption{\textbf{Hyperparameters of Ruler-SI.} The search pool contains 300 tasks for all benchmarks except BFCL, which contains 248.}
\label{tab:app_settings}
\begin{tabularx}{\linewidth}{l >{\raggedright\arraybackslash}X c}
\toprule
Symbol & Description & Value \\
\midrule
$K$ & Initial comparisons for noise estimation & 3 \\
$q_\alpha$ & Normal critical value at $\alpha=0.05$ & 1.96 \\
$\ell$ & Evaluation block size & 10 \\
$n_f$ & Minimum tasks for early rejection & 30 \\
$\beta$ & Target early-rejection probability & 0.1 \\
$c_\beta$ & Rejection margin at $J=300$ & 2.14 \\
$\lambda$ & Gate regularization coefficient & $9.6\times10^{-5}$ \\
$\varepsilon$ & Risk limit for early stopping & 0.0975 \\
$\tau$ & Calibrated stopping threshold & 0.0595 \\
\bottomrule
\end{tabularx}
	\vspace{-7pt}
\end{wraptable}

\textbf{Learned stopping gate.}
The gate estimates the probability that the optimizer's original rule yields the same decision after $j$ tasks as it does at the full budget $J$. Training examples are collected from Meta-Harness and HarnessFix runs with GPT-6 Luna. Each checkpoint is labeled by whether the two decisions agree. The gate uses features describing candidate performance, evaluation progress, and decision stability. These include the normalized score $z_j$, its distance to the early-rejection boundary, the evaluated fraction $j/J$, and the number of remaining tasks. Other features capture how consistently the candidate outperforms its reference and whether the remaining tasks can reverse its lead. Optimizer identities are excluded to aid transfer across optimizers.

The gate is an $\ell_1$-regularized logistic regression model trained on standardized features. The regularization coefficient $\lambda$ is selected through three-fold cross-validation grouped by search run to minimize log-loss. The final model is trained on all training runs. For decision replay on these runs, each run is evaluated using a model trained without that run. When all observed paired score differences are identical, $s_j=0$ and $z_j$ is undefined. In this case, Ruler-SI skips early rejection at the current checkpoint, sets $z_j=0$, and uses a positive fallback value for features that require division by the standard error.

\finishwrap

\textbf{Calibrating the stopping threshold.}
Ruler-SI uses conformal risk control \citep{angelopoulos2024conformal} to calibrate the stopping threshold $\tau$ on $N=31$ Qwen3-14B search runs from Meta-Harness and HarnessFix. Each run is replayed under 200 random task orders using the same online noise estimation procedure as deployment.

For loss normalization in Equation~\eqref{eq:crc_loss}, a common value of $\delta$ is computed for each model--benchmark setting by pooling the first ten paired score differences from each comparison across calibration runs. This shared scale is used only to measure the loss during calibration. All stopping decisions use the online estimate from the current search. The run-level loss is averaged over comparisons and task orders.

Because disagreement with the full-budget decision need not increase monotonically with $\tau$, calibration uses a monotone upper bound on the loss. For each comparison, the bound accounts for any disagreement with the full-budget decision from the stopping point through the end of the comparison, including early rejection. Let $\hat{R}^{*}(\tau)$ denote the average upper bound across calibration runs.

Ruler-SI selects the largest threshold on a grid from $10^{-4}$ to $0.5$ satisfying
\begin{equation}
\label{eq:crc_calibration}
\frac{N}{N+1}\hat{R}^{*}(\tau)+\frac{2}{N+1}\leq\varepsilon,
\end{equation}
where the second term accounts for the finite calibration sample and the maximum loss of two. The risk limit $\varepsilon=0.0975$ is determined on separate GPT-6 Luna development runs. Calibration yields $\tau=0.0595$, with a corrected empirical risk bound of $0.0965$. The resulting threshold remains fixed across all evaluation settings.

\textbf{Conditions for risk control.}
Conformal risk control requires bounded, monotone, and exchangeable run-level loss functions. The loss in Equation~\eqref{eq:crc_loss} is bounded by two. For both calibration optimizers, the original budget covers all available evaluation tasks, so the budget limit $J$ remains unchanged across thresholds. Increasing $\tau$ can only move the stopping point earlier or leave it unchanged. Since the upper bound accounts for all subsequent disagreements and early rejection is independent of $\tau$, the resulting loss bound is nondecreasing in $\tau$. Under exchangeability of the calibration and future run-level loss functions, conformal risk control bounds the expected early-stopping loss by $\varepsilon$. Appendix~\ref{sec:app_risk} reports the observed losses and sensitivity to $\tau$.

\Needspace{90pt}
\section{Decision Stability}
\label{sec:app_stability}

\textbf{Evaluation protocol.}
To examine how quickly validation decisions stabilize, Figure~\ref{fig:decision_stability} uses Meta-Harness evaluation traces on HotpotQA, HoVer, and WebShop with both backbone models. These benchmarks share a 300-task search pool, allowing direct comparisons under the same evaluation budget. For each of 200 random task orders, the pool is split equally into 150 evaluation tasks and 150 reserved tasks. The original Meta-Harness validation rule accepts candidates with positive mean paired gains. Every ten tasks, the decision based on the first $j$ tasks is compared with the full-budget decision at $N=150$. This analysis uses no early stopping.

\textbf{Candidate grouping and aggregation.}
Candidates are grouped by their mean paired gain $\Delta_{\mathrm{res}}$ on reserved tasks. The grouping threshold $\delta$ follows Equation~\eqref{eq:mdg} with $n_E=300$. Candidates are classified as clearly better when $\Delta_{\mathrm{res}}\geq2\delta$, clearly worse when $\Delta_{\mathrm{res}}\leq-2\delta$, and near-neutral when $|\Delta_{\mathrm{res}}|\leq\delta$. Intermediate cases are excluded to keep the groups distinct. Since reserved tasks vary across random orders, group membership is determined separately for each order. Agreement rates are pooled across settings with equal weight for each comparison--order pair. Shaded bands indicate 95\% bootstrap confidence intervals obtained by resampling comparisons.

\section{Search-Time and Test-Set Gains}
\label{sec:app_leads}

\begin{figure*}[!htbp]
\centering
\includegraphics[width=\textwidth]{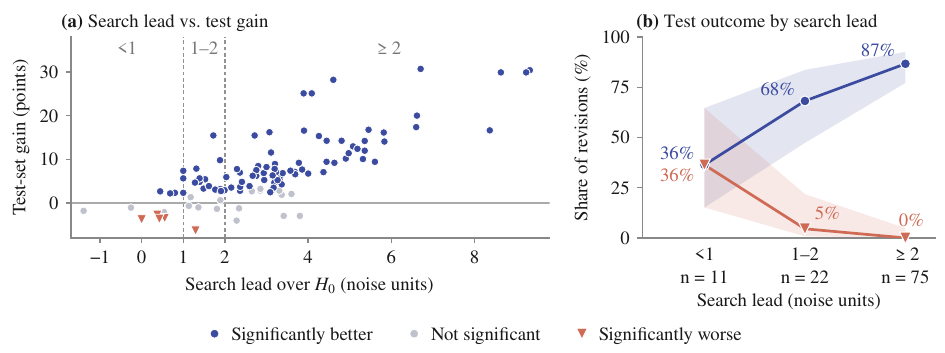}
	\vspace{-.3in}
\caption{\textbf{Relationship between search-time and test-set gains.} Panel (a) compares the normalized score $z$ during search with the test-set gain over $H_0$. Colors indicate test-set outcomes. Panel (b) reports the proportions of selected revisions that significantly outperform or underperform $H_0$ within each score range. Error bars indicate 95\% Wilson intervals treating revisions as independent.}
\label{fig:gain_credibility}
\end{figure*}

To examine whether normalized scores during search reflect improvements on unseen tasks, Figure~\ref{fig:gain_credibility} compares the search-time and test-set performance of revisions selected by original validation and Ruler-SI in Section~\ref{sec:deployment_results}. Runs that retain $H_0$ are excluded. For each selected revision, the normalized score $z$ is computed against $H_0$ on the same search tasks using Equation~\eqref{eq:z_statistic}.

Higher normalized scores are associated with more reliable test-set improvements. Among the 75 revisions with $z\geq2$, 65 significantly outperform $H_0$ on the test set, and none significantly underperform it. However, 15 of the 22 revisions with $1\leq z<2$ also significantly outperform $H_0$. A strict threshold of $z\geq2$ would exclude these beneficial revisions. This finding supports using normalized scores to guide evaluation without requiring statistical significance for acceptance.

Search-time gains also tend to be larger than test-set gains. For revisions with $z\geq2$, the average gain decreases from 14.7 points during search to 9.8 points on the test set. For revisions with $1\leq z<2$, it decreases from 5.2 to 3.5 points. This gap shows why final selection should account for uncertainty in estimated gains.

\Needspace{170pt}
\section{Distribution of Candidate Gains}
\label{sec:app_limits}

\begin{wrapfigure}{r}{0.48\textwidth}
	\vspace{-15pt}
\centering
\includegraphics[width=\linewidth]{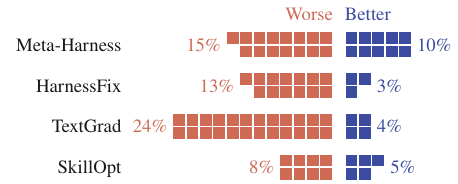}
\caption{\textbf{Candidate performance relative to the parent on reserved tasks.} Each square represents 1\% of the candidates from an optimizer in decision replay. Blue and red squares indicate candidates that significantly outperform and underperform their parents, respectively. Candidates with no significant difference are omitted.}
\label{fig:candidates}
	\vspace{-15pt}
\end{wrapfigure}

Figure~\ref{fig:candidates} shows the distribution of candidate gains across the four optimizers in decision replay. Only 3\%--10\% of candidates significantly outperform their parents on reserved tasks, while 8\%--24\% significantly underperform them. The remaining 72\%--87\% show no statistically significant difference. The low proportion of clear improvements motivates early rejection of unpromising candidates. At the same time, beneficial revisions are hard to distinguish from noise, so acceptance criteria should not be overly conservative.

\finishwrap

\section{Additional Results}
\label{sec:app_stats}

\subsection{Risk and Sensitivity Analysis}
\label{sec:app_risk}

\begin{figure*}[!htbp]
\centering
\includegraphics[width=\textwidth]{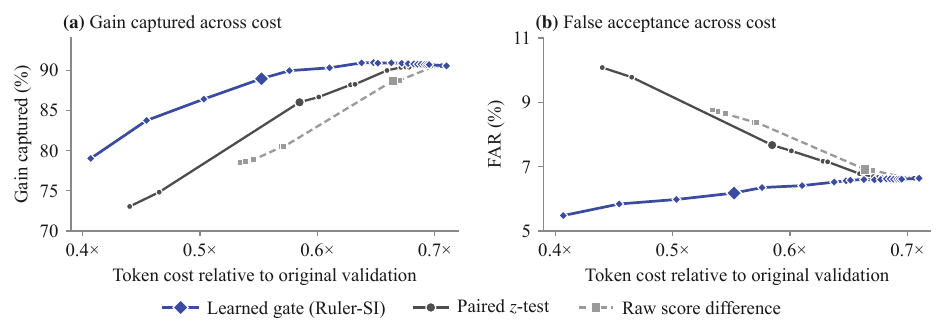}
\caption{\textbf{Comparison of stopping rules in decision replay.} Results are aggregated across optimizers and backbone models. Each marker represents a stopping threshold. Larger markers indicate thresholds selected through conformal risk control under the same risk limit.}
\label{fig:gate_cost}
\end{figure*}

\textbf{Early-stopping risk and threshold sensitivity.}
Across gate-training, calibration, and held-out optimizer runs, the observed early-stopping loss ranges from $0.025$ to $0.033$, well below the risk limit $\varepsilon=0.0975$. Meanwhile, the learned gate stops 54\%--62\% of comparisons before reaching the budget limit. For gate-training runs, each run is evaluated using a model trained without that run.

\Needspace{190pt}
\begin{wraptable}{r}{0.54\textwidth}
\vspace{-10pt}
\centering
\footnotesize
\setlength{\tabcolsep}{2.5pt}
\caption{\textbf{Sensitivity to the gate cutoff $\tau$} on Meta-Harness and HarnessFix runs. The CRC bound on the expected early-stopping loss is compared with $\varepsilon = 0.0975$, both in units of $\delta$. Gain captured is in percent, its margin over a cost-matched fixed sample in points, and cost is token usage relative to original validation. Bold marks the deployed cutoff.}
\label{tab:ablation_params}
\begin{tabularx}{\linewidth}{>{\raggedright\arraybackslash}X cccc}
\toprule
Gate cutoff $\tau$ & 0.0254 & 0.0516 & \textbf{0.0595} & 0.0750 \\
\midrule
CRC bound (units of $\delta$) & 0.085 & 0.091 & 0.096 & 0.104 \\
\addlinespace[2pt]
\multicolumn{5}{l}{\modelicon[0.93em]{qwen}\textit{Qwen3-14B, calibration runs}} \\
\quad Early-stopping loss ($\delta$) & 0.023 & 0.028 & 0.033 & 0.039 \\
\quad Gain captured & 91.2 & 90.1 & 89.0 & 87.1 \\
\quad Margin over fixed & $+7.4$ & $+7.8$ & $+8.0$ & $+8.2$ \\
\quad Cost & 0.59$\times$ & 0.54$\times$ & 0.52$\times$ & 0.48$\times$ \\
\addlinespace[2pt]
\multicolumn{5}{l}{\modelicon{openai}\textit{GPT-6 Luna, gate-training runs}} \\
\quad Early-stopping loss ($\delta$) & 0.015 & 0.021 & 0.028 & 0.034 \\
\quad Gain captured & 89.8 & 88.4 & 86.5 & 85.1 \\
\quad Margin over fixed & $+10.6$ & $+11.4$ & $+9.8$ & $+10.6$ \\
\quad Cost & 0.59$\times$ & 0.54$\times$ & 0.52$\times$ & 0.48$\times$ \\
\bottomrule
\end{tabularx}
\vspace{-10pt}
\end{wraptable}

Table~\ref{tab:ablation_params} examines the sensitivity of Ruler-SI to the stopping threshold $\tau$. Increasing $\tau$ allows more comparisons to stop early, reducing evaluation cost at the expense of higher early-stopping loss. Across the tested thresholds, gain captured varies by at most five percentage points for each backbone model. Ruler-SI consistently outperforms fixed-budget evaluation at matched budgets. The selected threshold $\tau=0.0595$ is the largest value on the calibration grid that satisfies the risk limit.

\textbf{Comparison with simpler stopping rules.}
To examine whether simpler stopping rules can replace the learned gate, Figure~\ref{fig:gate_cost} compares it with a paired $z$-test and a raw score-difference threshold while keeping all other components unchanged. The paired $z$-test stops once $|z_j|$ exceeds a threshold, and the raw score-difference rule stops once the absolute mean paired difference $|\bar{d}_j|$ exceeds one. Conformal risk control on the same calibration runs and risk limit sets these thresholds at $|z_j| = 1.55$ and $|\bar{d}_j| = 20.5$ points.

\finishwrap
\Needspace{135pt}
\begin{wraptable}{r}{0.54\textwidth}
\centering
\footnotesize
\setlength{\tabcolsep}{2.5pt}
\caption{\textbf{Sensitivity to online noise estimation.}
Ruler-SI estimates $\hat{\sigma}_d$ from the first ten
tasks of the listed comparisons. Results are aggregated
as in Table~\ref{tab:rules}; the shaded row is the default.}
\label{tab:noise_scale}
\begin{tabularx}{\linewidth}{>{\raggedright\arraybackslash}X cccc}
\toprule
Comparisons used & Gain & & & \\
for estimation & captured $\uparrow$ & Recall $\uparrow$
& FAR $\downarrow$ & Cost $\downarrow$ \\
\midrule
Current only & 88 & 82.6 & 6.6 & 0.55$\times$ \\
\rowcolor{oursrow}
First 3 comparisons & 89 & 82.3 & 6.2 & 0.55$\times$ \\
First 5 comparisons & 89 & 82.4 & 6.3 & 0.56$\times$ \\
First 10 comparisons & 88 & 82.5 & 6.5 & 0.56$\times$ \\
\bottomrule
\end{tabularx}
\end{wraptable}

At comparable budgets ranging from 40\% to 65\% of the original validation cost, the learned gate captures more gain while maintaining a lower FAR. One advantage of the learned gate is its ability to account for both the normalized score and evaluation progress. Comparisons with similar observed gains can differ in how likely additional tasks are to reverse the current decision. By using this information, the learned gate reduces evaluation cost from 71\% to 55\% of the original validation cost, compared with 66\% for the raw score-difference rule.

\textbf{Sensitivity to online noise estimation.}
Table~\ref{tab:noise_scale} examines how the number of initial comparisons used to estimate $\hat{\sigma}_d$ affects validation performance. Using the first three, five, or ten comparisons yields similar results, with gain captured ranging from 88\% to 89\% and evaluation cost remaining at 55\%--56\% of the original validation cost. Estimating $\hat{\sigma}_d$ from the current comparison alone slightly reduces gain captured and increases FAR. The limited sensitivity to the number of initial comparisons is consistent with the role of $\hat{\sigma}_d$ in setting the early-rejection target, while each candidate's normalized score uses its own outcomes. Ruler-SI therefore uses the first three comparisons, at no extra evaluation cost.

\finishwrap

\subsection{Per-Setting Results}
\label{sec:app_per_setting}

\textbf{Decision replay.}
Table~\ref{tab:decisions} reports decision value for each combination of optimizer, benchmark, and backbone model. Decision value measures the average reserved-task gain retained by each validation rule before normalization by the oracle gain.

\textbf{Final selection on identical candidates.}
Table~\ref{tab:deployed} reports test-set accuracy for each validation rule when selecting from identical candidate pools. Averaged across settings, Ruler-SI performs comparably to original validation and improves test-set accuracy by 0.52 percentage points over fixed-budget evaluation at matched budgets.

\begingroup
\scriptsize
\setlength{\tabcolsep}{5pt}
\renewcommand{\arraystretch}{0.92}
\begin{xltabular}{\linewidth}{l *{6}{>{\centering\arraybackslash}X}}
\caption{\textbf{Decision replay by backbone model, optimizer, and benchmark.} Value is the mean reserved-task gain per decision in points, with rejected candidates counted as zero. FAR is the false-acceptance rate in percent; cost is token usage relative to original validation. Bold and underline mark the best and second-best value per benchmark and optimizer. Baseline definitions and budget matching follow Appendix~\ref{sec:app_baselines}. $^\dagger$Matched budget. $^\ddagger$Own budget.}
\label{tab:decisions}\\
\toprule
 & \multicolumn{4}{c}{Value per benchmark $\uparrow$} & \multicolumn{2}{c}{All benchmarks} \\
\cmidrule(lr){2-5}\cmidrule(lr){6-7}
Optimizer and validation rule & HotpotQA & HoVer & BFCL & WebShop & FAR $\downarrow$ & Cost \\
\midrule
\endfirsthead
\caption[]{Decision replay by backbone model, optimizer, and benchmark (continued).}\\
\toprule
 & \multicolumn{4}{c}{Value per benchmark $\uparrow$} & \multicolumn{2}{c}{All benchmarks} \\
\cmidrule(lr){2-5}\cmidrule(lr){6-7}
Optimizer and validation rule & HotpotQA & HoVer & BFCL & WebShop & FAR $\downarrow$ & Cost \\
\midrule
\endhead
\midrule
\multicolumn{7}{r}{\footnotesize Continued on next page}\\
\endfoot
\bottomrule
\endlastfoot
\rowcolor{gray!12}\multicolumn{7}{l}{\modelicon[0.93em]{qwen}\textit{Qwen3-14B}} \\*
Meta-Harness \citep{metaharness} & \textbf{1.49} & \textbf{1.75} & 0.32 & \textbf{0.67} & 6.1 & 1.00$\times$ \\*
\quad + Fixed sample$^\dagger$ & 1.37 & 1.55 & \textbf{0.35} & 0.56 & 7.6 & 0.48$\times$ \\
\quad + HarnessBank gate \citep{harnessbank}$^\dagger$ & 0.58 & 0.68 & 0.17 & 0.25 & 0.2 & 0.48$\times$ \\
\quad + PACE \citep{pace}$^\dagger$ & 0.42 & 0.48 & 0.07 & 0.08 & 0.0 & 0.48$\times$ \\
\quad + RRSI noise band \citep{rrsi}$^\dagger$ & 1.19 & 1.20 & 0.28 & 0.38 & 1.1 & 0.48$\times$ \\
\quad + GEPA protocol \citep{gepa}$^\ddagger$ & 0.47 & 0.32 & 0.11 & 0.02 & 7.4 & 0.16$\times$ \\
\rowcolor{oursrow}\quad \textbf{+ Ruler-SI (ours)} & \underline{1.41} & \underline{1.69} & \textbf{0.35} & \textbf{0.67} & 4.3 & 0.48$\times$ \\
\addlinespace[2pt]
HarnessFix \citep{harnessfix} & $-$0.19 & \textbf{0.67} & \underline{0.68} & \textbf{0.59} & 16.7 & 1.00$\times$ \\*
\quad + Fixed sample$^\dagger$ & \underline{0.10} & 0.30 & \underline{0.68} & 0.20 & 14.6 & 0.58$\times$ \\
\quad + HarnessBank gate \citep{harnessbank}$^\dagger$ & \underline{0.10} & 0.01 & 0.18 & 0.07 & 0.0 & 0.57$\times$ \\
\quad + PACE \citep{pace}$^\dagger$ & 0.00 & 0.00 & 0.03 & 0.01 & 0.0 & 0.57$\times$ \\
\quad + RRSI noise band \citep{rrsi}$^\dagger$ & \textbf{0.23} & 0.07 & 0.54 & 0.28 & 0.8 & 0.57$\times$ \\
\quad + GEPA protocol \citep{gepa}$^\ddagger$ & $-$0.16 & $-$0.05 & 0.18 & 0.06 & 8.5 & 0.15$\times$ \\
\rowcolor{oursrow}\quad \textbf{+ Ruler-SI (ours)} & $-$0.01 & \underline{0.54} & \textbf{0.69} & \underline{0.52} & 13.7 & 0.58$\times$ \\
\addlinespace[2pt]
TextGrad \citep{textgrad} & \textbf{0.98} & $-$0.12 & \underline{1.54} & $-$0.28 & 6.6 & 1.00$\times$ \\*
\quad + Fixed sample$^\dagger$ & \underline{0.87} & $-$0.07 & $-$0.70 & $-$0.68 & 12.6 & 0.58$\times$ \\
\quad + HarnessBank gate \citep{harnessbank}$^\dagger$ & 0.06 & 0.07 & 0.10 & \underline{$-$0.02} & 0.3 & 0.58$\times$ \\
\quad + PACE \citep{pace}$^\dagger$ & 0.01 & 0.04 & 0.03 & \textbf{0.00} & 0.1 & 0.58$\times$ \\
\quad + RRSI noise band \citep{rrsi}$^\dagger$ & 0.39 & \underline{0.20} & 0.57 & $-$0.05 & 0.5 & 0.58$\times$ \\
\quad + GEPA protocol \citep{gepa}$^\ddagger$ & 0.07 & $-$0.21 & $-$0.84 & $-$0.48 & 9.4 & 0.21$\times$ \\
\rowcolor{oursrow}\quad \textbf{+ Ruler-SI (ours)} & 0.84 & \textbf{0.41} & \textbf{1.56} & $-$0.15 & 3.3 & 0.57$\times$ \\
\addlinespace[2pt]
SkillOpt \citep{skillopt} & \underline{0.26} & 0.45 & $-$0.03 & $-$0.13 & 30.5 & 1.00$\times$ \\*
\quad + Fixed sample$^\dagger$ & 0.21 & 0.45 & $-$0.06 & $-$0.10 & 32.3 & 0.63$\times$ \\
\quad + HarnessBank gate \citep{harnessbank}$^\dagger$ & 0.11 & 0.45 & \textbf{0.04} & \underline{$-$0.02} & 1.3 & 0.63$\times$ \\
\quad + PACE \citep{pace}$^\dagger$ & 0.03 & 0.31 & 0.00 & \textbf{0.00} & 0.0 & 0.63$\times$ \\
\quad + RRSI noise band \citep{rrsi}$^\dagger$ & 0.25 & \textbf{0.57} & \textbf{0.04} & $-$0.05 & 4.8 & 0.63$\times$ \\
\quad + GEPA protocol \citep{gepa}$^\ddagger$ & 0.07 & 0.20 & $-$0.09 & \underline{$-$0.02} & 10.2 & 0.14$\times$ \\
\rowcolor{oursrow}\quad \textbf{+ Ruler-SI (ours)} & \textbf{0.27} & \underline{0.51} & $-$0.02 & $-$0.12 & 26.5 & 0.63$\times$ \\
\midrule
\rowcolor{gray!12}\multicolumn{7}{l}{\modelicon{openai}\textit{GPT-6 Luna}} \\*
Meta-Harness \citep{metaharness} & \textbf{2.62} & \textbf{2.08} & $-$0.15 & 0.03 & 8.3 & 1.00$\times$ \\*
\quad + Fixed sample$^\dagger$ & 2.33 & 2.02 & $-$0.38 & $-$0.24 & 10.9 & 0.51$\times$ \\
\quad + HarnessBank gate \citep{harnessbank}$^\dagger$ & 1.53 & 1.26 & \underline{$-$0.02} & 0.03 & 0.2 & 0.51$\times$ \\
\quad + PACE \citep{pace}$^\dagger$ & 1.22 & 1.10 & \textbf{$-$0.01} & 0.01 & 0.0 & 0.51$\times$ \\
\quad + RRSI noise band \citep{rrsi}$^\dagger$ & 1.54 & 1.29 & $-$0.03 & \textbf{0.05} & 0.4 & 0.51$\times$ \\
\quad + GEPA protocol \citep{gepa}$^\ddagger$ & 0.79 & 0.77 & $-$0.36 & $-$0.38 & 9.1 & 0.19$\times$ \\
\rowcolor{oursrow}\quad \textbf{+ Ruler-SI (ours)} & \underline{2.52} & \underline{2.04} & $-$0.16 & \textbf{0.05} & 6.0 & 0.51$\times$ \\
\addlinespace[2pt]
HarnessFix \citep{harnessfix} & 0.00 & 2.00 & \textbf{7.11} & $-$0.49 & 12.5 & 1.00$\times$ \\*
\quad + Fixed sample$^\dagger$ & $-$0.37 & \underline{2.02} & \underline{6.47} & $-$0.45 & 12.4 & 0.51$\times$ \\
\quad + HarnessBank gate \citep{harnessbank}$^\dagger$ & \textbf{1.68} & 0.14 & 1.38 & \underline{$-$0.01} & 2.1 & 0.51$\times$ \\
\quad + PACE \citep{pace}$^\dagger$ & 1.18 & 0.03 & 0.76 & \textbf{0.00} & 0.7 & 0.51$\times$ \\
\quad + RRSI noise band \citep{rrsi}$^\dagger$ & \underline{1.41} & 0.31 & 2.43 & \underline{$-$0.01} & 3.4 & 0.51$\times$ \\
\quad + GEPA protocol \citep{gepa}$^\ddagger$ & $-$0.45 & 0.48 & 2.49 & $-$0.37 & 9.8 & 0.24$\times$ \\
\rowcolor{oursrow}\quad \textbf{+ Ruler-SI (ours)} & 0.08 & \textbf{2.09} & 6.40 & $-$0.41 & 11.4 & 0.53$\times$ \\
\addlinespace[2pt]
TextGrad \citep{textgrad} & 1.73 & \underline{0.49} & $-$0.27 & \underline{0.18} & 1.2 & 1.00$\times$ \\*
\quad + Fixed sample$^\dagger$ & \underline{1.78} & 0.32 & $-$0.34 & 0.03 & 3.1 & 0.54$\times$ \\
\quad + HarnessBank gate \citep{harnessbank}$^\dagger$ & 0.22 & 0.39 & \textbf{$-$0.17} & 0.01 & 0.0 & 0.54$\times$ \\
\quad + PACE \citep{pace}$^\dagger$ & 0.05 & 0.13 & \underline{$-$0.20} & 0.00 & 0.0 & 0.54$\times$ \\
\quad + RRSI noise band \citep{rrsi}$^\dagger$ & 0.33 & 0.41 & $-$0.22 & 0.03 & 0.1 & 0.54$\times$ \\
\quad + GEPA protocol \citep{gepa}$^\ddagger$ & 0.27 & $-$0.63 & $-$0.32 & $-$0.52 & 7.0 & 0.25$\times$ \\
\rowcolor{oursrow}\quad \textbf{+ Ruler-SI (ours)} & \textbf{1.79} & \textbf{0.87} & $-$0.49 & \textbf{0.21} & 0.3 & 0.53$\times$ \\
\addlinespace[2pt]
SkillOpt \citep{skillopt} & 0.92 & \underline{2.32} & \textbf{0.64} & $-$0.33 & 12.6 & 1.00$\times$ \\*
\quad + Fixed sample$^\dagger$ & \underline{0.93} & 2.18 & 0.41 & $-$0.36 & 14.9 & 0.58$\times$ \\
\quad + HarnessBank gate \citep{harnessbank}$^\dagger$ & 0.82 & 1.83 & 0.06 & \underline{$-$0.01} & 0.3 & 0.58$\times$ \\
\quad + PACE \citep{pace}$^\dagger$ & 0.61 & 1.67 & 0.02 & \textbf{0.00} & 0.2 & 0.58$\times$ \\
\quad + RRSI noise band \citep{rrsi}$^\dagger$ & 0.80 & 2.06 & 0.08 & $-$0.02 & 1.0 & 0.58$\times$ \\
\quad + GEPA protocol \citep{gepa}$^\ddagger$ & 0.27 & 0.74 & 0.03 & $-$0.17 & 14.5 & 0.22$\times$ \\
\rowcolor{oursrow}\quad \textbf{+ Ruler-SI (ours)} & \textbf{1.04} & \textbf{2.37} & \underline{0.58} & $-$0.26 & 9.7 & 0.58$\times$ \\
\end{xltabular}
\endgroup

\begingroup
\scriptsize
\setlength{\tabcolsep}{4pt}
\renewcommand{\arraystretch}{0.95}
\begin{xltabular}{\linewidth}{l *{5}{>{\centering\arraybackslash}X}}
\caption{\textbf{Test-set accuracy of the deployed harness} in percent, mean over three seeds and the two runs of each optimizer, backbone model and benchmark. Bold: best per optimizer. $^\dagger$Matched budget. $^\ddagger$Own budget.}
\label{tab:deployed}\\
\toprule
Optimizer and validation rule & HotpotQA & HoVer & BFCL & WebShop & Avg. \\
\midrule
\endfirsthead
\caption[]{Test-set accuracy of the deployed harness (continued).}\\
\toprule
Optimizer and validation rule & HotpotQA & HoVer & BFCL & WebShop & Avg. \\
\midrule
\endhead
\midrule
\multicolumn{6}{r}{\footnotesize Continued on next page}\\
\endfoot
\bottomrule
\endlastfoot
\rowcolor{gray!12}\multicolumn{6}{l}{\modelicon[0.93em]{qwen}\textit{Qwen3-14B}} \\*
Initial harness $H_0$ & 43.2 & 49.3 & 23.4 & 25.8 & 35.4 \\
\addlinespace[2pt]
Meta-Harness \citep{metaharness} & \textbf{51.1} & 62.9 & 30.8 & \textbf{31.9} & 44.2 \\*
\quad + Fixed sample$^\dagger$ & 50.9 & \textbf{64.1} & 30.4 & \textbf{31.9} & \textbf{44.3} \\
\quad + HarnessBank gate \citep{harnessbank}$^\dagger$ & 47.0 & 59.3 & 30.2 & 25.8 & 40.6 \\
\quad + PACE \citep{pace}$^\dagger$ & 43.2 & 57.7 & 26.7 & 25.8 & 38.3 \\
\quad + RRSI noise band \citep{rrsi}$^\dagger$ & 47.8 & 63.0 & 30.2 & 25.8 & 41.7 \\
\quad + GEPA protocol \citep{gepa}$^\ddagger$ & 45.9 & 60.0 & \textbf{36.1} & 29.0 & 42.7 \\
\rowcolor{oursrow}\quad \textbf{+ Ruler-SI (ours)} & 50.4 & 61.4 & 30.2 & 31.4 & 43.4 \\
\addlinespace[2pt]
HarnessFix \citep{harnessfix} & 45.0 & 48.7 & \textbf{28.6} & \textbf{29.9} & 38.1 \\*
\quad + Fixed sample$^\dagger$ & 45.0 & 49.3 & \textbf{28.6} & 27.6 & 37.6 \\
\quad + HarnessBank gate \citep{harnessbank}$^\dagger$ & 43.2 & 49.3 & 24.0 & 25.8 & 35.6 \\
\quad + PACE \citep{pace}$^\dagger$ & 43.2 & 49.3 & 23.4 & 25.8 & 35.4 \\
\quad + RRSI noise band \citep{rrsi}$^\dagger$ & 42.1 & 47.7 & 23.4 & 28.2 & 35.4 \\
\quad + GEPA protocol \citep{gepa}$^\ddagger$ & \textbf{47.7} & 49.3 & 25.4 & 28.8 & 37.8 \\
\rowcolor{oursrow}\quad \textbf{+ Ruler-SI (ours)} & 47.5 & \textbf{50.9} & 26.2 & 28.7 & \textbf{38.3} \\
\addlinespace[2pt]
TextGrad \citep{textgrad} & 48.6 & 49.0 & 36.9 & 22.6 & 39.3 \\*
\quad + Fixed sample$^\dagger$ & 49.4 & 49.2 & \textbf{37.2} & 22.6 & 39.6 \\
\quad + HarnessBank gate \citep{harnessbank}$^\dagger$ & 46.3 & 49.3 & 23.4 & 25.8 & 36.2 \\
\quad + PACE \citep{pace}$^\dagger$ & 43.2 & 49.3 & 23.4 & 25.8 & 35.4 \\
\quad + RRSI noise band \citep{rrsi}$^\dagger$ & 49.2 & 49.3 & 27.1 & 25.8 & 37.9 \\
\quad + GEPA protocol \citep{gepa}$^\ddagger$ & 43.2 & \textbf{54.5} & 35.1 & \textbf{26.5} & 39.8 \\
\rowcolor{oursrow}\quad \textbf{+ Ruler-SI (ours)} & \textbf{49.7} & 54.4 & 34.8 & \textbf{26.5} & \textbf{41.3} \\
\addlinespace[2pt]
SkillOpt \citep{skillopt} & 48.5 & \textbf{60.3} & \textbf{34.4} & 25.8 & 42.2 \\*
\quad + Fixed sample$^\dagger$ & \textbf{49.9} & 59.4 & \textbf{34.4} & 26.2 & \textbf{42.5} \\
\quad + HarnessBank gate \citep{harnessbank}$^\dagger$ & 48.8 & 59.8 & 29.3 & 27.3 & 41.3 \\
\quad + PACE \citep{pace}$^\dagger$ & 43.2 & 59.8 & 23.4 & 25.8 & 38.0 \\
\quad + RRSI noise band \citep{rrsi}$^\dagger$ & 49.1 & 59.4 & 29.3 & \textbf{27.8} & 41.4 \\
\quad + GEPA protocol \citep{gepa}$^\ddagger$ & 44.8 & 53.8 & 32.3 & 26.8 & 39.4 \\
\rowcolor{oursrow}\quad \textbf{+ Ruler-SI (ours)} & 48.8 & 60.0 & 34.3 & 25.7 & 42.2 \\
\midrule
\rowcolor{gray!12}\multicolumn{6}{l}{\modelicon{openai}\textit{GPT-6 Luna}} \\*
Initial harness $H_0$ & 29.0 & 67.5 & 48.9 & 41.5 & 46.7 \\
\addlinespace[2pt]
Meta-Harness \citep{metaharness} & \textbf{54.2} & 84.5 & 51.9 & 39.6 & \textbf{57.5} \\*
\quad + Fixed sample$^\dagger$ & 51.1 & \textbf{85.5} & \textbf{52.2} & 41.5 & \textbf{57.5} \\
\quad + HarnessBank gate \citep{harnessbank}$^\dagger$ & 44.1 & 74.5 & 49.8 & 41.5 & 52.5 \\
\quad + PACE \citep{pace}$^\dagger$ & 44.4 & 80.2 & 49.9 & 41.5 & 54.0 \\
\quad + RRSI noise band \citep{rrsi}$^\dagger$ & 49.3 & 74.5 & 49.8 & 41.5 & 53.8 \\
\quad + GEPA protocol \citep{gepa}$^\ddagger$ & 48.7 & 70.0 & 51.9 & 41.5 & 53.0 \\
\rowcolor{oursrow}\quad \textbf{+ Ruler-SI (ours)} & 49.3 & 82.6 & 49.9 & 39.6 & 55.3 \\
\addlinespace[2pt]
HarnessFix \citep{harnessfix} & 29.0 & 71.2 & 48.9 & 40.6 & 47.4 \\*
\quad + Fixed sample$^\dagger$ & 29.0 & 67.5 & 48.9 & 41.5 & 46.7 \\
\quad + HarnessBank gate \citep{harnessbank}$^\dagger$ & 29.0 & 67.5 & 48.9 & 41.5 & 46.7 \\
\quad + PACE \citep{pace}$^\dagger$ & \textbf{45.1} & 67.5 & \textbf{50.0} & 41.5 & 51.0 \\
\quad + RRSI noise band \citep{rrsi}$^\dagger$ & \textbf{45.1} & 67.5 & \textbf{50.0} & 41.5 & 51.0 \\
\quad + GEPA protocol \citep{gepa}$^\ddagger$ & 38.6 & 67.5 & 48.7 & 41.5 & 49.1 \\
\rowcolor{oursrow}\quad \textbf{+ Ruler-SI (ours)} & 41.2 & \textbf{75.3} & 49.9 & 41.5 & \textbf{52.0} \\
\addlinespace[2pt]
TextGrad \citep{textgrad} & \textbf{55.7} & 69.9 & 45.4 & \textbf{43.4} & 53.6 \\*
\quad + Fixed sample$^\dagger$ & 55.1 & 65.6 & 45.4 & 42.9 & 52.3 \\
\quad + HarnessBank gate \citep{harnessbank}$^\dagger$ & 37.3 & 69.9 & 49.0 & 41.5 & 49.4 \\
\quad + PACE \citep{pace}$^\dagger$ & 37.3 & 69.9 & 49.0 & 41.5 & 49.4 \\
\quad + RRSI noise band \citep{rrsi}$^\dagger$ & 42.7 & 69.9 & 46.5 & 41.5 & 50.1 \\
\quad + GEPA protocol \citep{gepa}$^\ddagger$ & 53.1 & 69.9 & \textbf{49.7} & 43.3 & \textbf{54.0} \\
\rowcolor{oursrow}\quad \textbf{+ Ruler-SI (ours)} & 49.9 & \textbf{70.6} & 46.8 & 43.1 & 52.6 \\
\addlinespace[2pt]
SkillOpt \citep{skillopt} & \textbf{52.4} & \textbf{72.2} & 53.0 & 44.1 & 55.4 \\*
\quad + Fixed sample$^\dagger$ & \textbf{52.4} & \textbf{72.2} & \textbf{54.0} & 43.6 & \textbf{55.5} \\
\quad + HarnessBank gate \citep{harnessbank}$^\dagger$ & 47.9 & 69.9 & 49.6 & 41.5 & 52.2 \\
\quad + PACE \citep{pace}$^\dagger$ & 47.9 & 60.3 & 48.9 & 41.5 & 49.6 \\
\quad + RRSI noise band \citep{rrsi}$^\dagger$ & 47.9 & 64.4 & 50.3 & 42.8 & 51.4 \\
\quad + GEPA protocol \citep{gepa}$^\ddagger$ & 50.0 & 67.5 & 52.4 & 43.0 & 53.2 \\
\rowcolor{oursrow}\quad \textbf{+ Ruler-SI (ours)} & 50.2 & 71.7 & 53.4 & \textbf{45.2} & 55.1 \\
\end{xltabular}
\endgroup

\section{Case Studies}
\label{sec:app_cases}

Four real decisions from Ruler-SI are traced from search to the test set. They cover each way a comparison or run can finish: early rejection for insufficient gain, stopping at the learned gate, deferring to the original rule at the cap, and final selection. Figure~\ref{fig:case_studies} shows all four trajectories. Values of $z$, the early-rejection line, and gate scores are recomputed from run logs and match the recorded decisions.

\subsection{Early Rejection}
\label{sec:case_futility_box}

\textbf{Early rejection blocks a harmful candidate kept by the original rule.}
This case shows a candidate that fails to build a lead and is dropped once unlikely to reach the target gain. The original rule deploys it.

\begin{figure}[!htbp]
\centering
\includegraphics[width=0.86\textwidth]{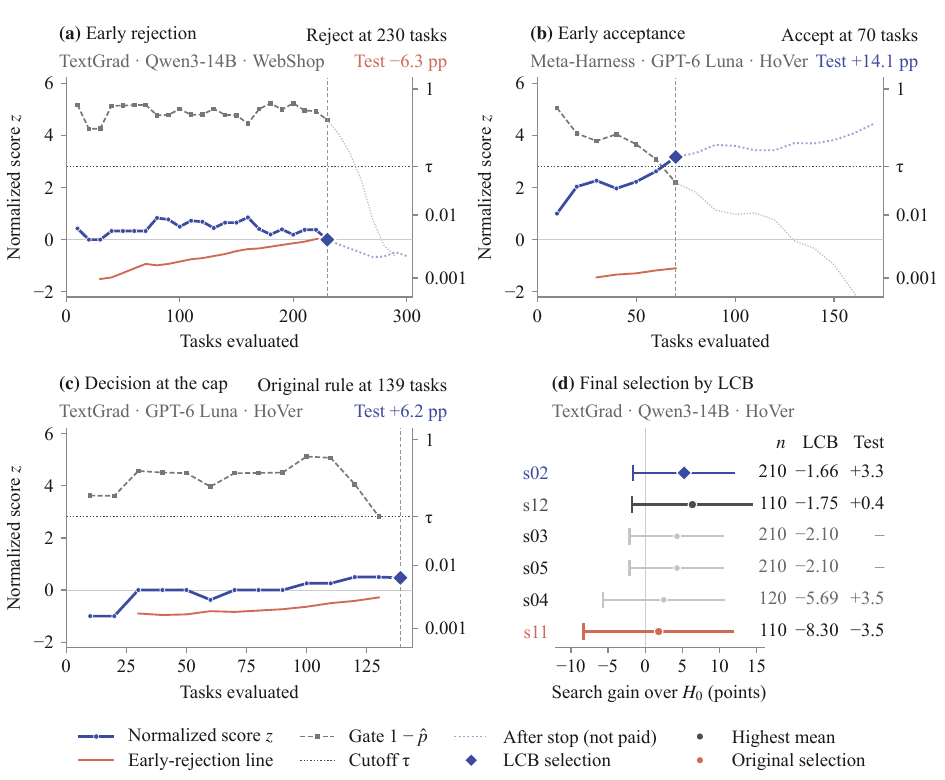}
\caption{\textbf{Four decisions traced from search to the test set.} Panels (a)--(c) display normalized score $z$ in noise units in blue on the left axis, with a diamond at the stopping check, the early-rejection line in red, and gate values $1 - \hat{p}$ in gray squares on the right log axis against dotted cutoff $\tau$. Light dotted blue lines show recorded outcomes beyond the stop that Ruler-SI did not pay for. Panel (d) shows eligible candidates by paired gain over $H_0$ during search with paired error bars whose left endpoint is the LCB. Blue marks the LCB choice, dark gray the highest mean, and red the original selection. Each panel reports the decision and test-set gain.}
\label{fig:case_studies}
\end{figure}

\begin{casebox}{TextGrad $|$ Qwen3-14B $|$ WebShop $|$ candidate s11 against $H_0$}
\casestep{1}{The original rule keeps the candidate.} TextGrad accepts a step whenever its validation mean does not fall below the current best version. It keeps this candidate and deploys it as the final harness, as does the matched-cost fixed sample.
\begin{caserecord}{TextGrad}
decision: keep \\
final harness: s11 \\
also deployed by: fixed sample at Ruler-SI's cost
\end{caserecord}
\casestep{2}{The evidence stalls, and early rejection drops it.} Savings in the budget account raise this comparison's cap to 300 tasks, beyond the 100 validation tasks. The normalized score stays between 0 and 0.85 noise units for 220 tasks, while the early-rejection line trends upward with $j$ toward the trajectory expected for a true gain of $\delta$, as Figure~\ref{fig:case_studies}(a) shows. At 230 tasks, $z$ falls to zero, below the line, and Ruler-SI rejects the candidate.
\begin{caserecord}{Ruler-SI}
cap from the budget account: 300 tasks \\
target gain: 5.20 points \\
at 230 tasks: paired gain $0.0$ points, z $= 0.00$, early-rejection line $+0.04$ \\
decision: reject early
\end{caserecord}
\casestep{3}{The test set confirms the rejection.}
\begin{caserecord}{Outcome}
test set, candidate s11: $-6.3$ points against $H_0$, significantly worse
\end{caserecord}
\end{casebox}

\noindent Even a non-negative gain on a fixed validation sample can reflect noise, so an early-rejection line rising with task count drops candidates unlikely to reach $\delta$.

\FloatBarrier

\subsection{Gate Early Stop}
\label{sec:case_gate}

\textbf{The learned gate accepts a clear gain early.}
This case shows the learned gate stopping a clear comparison early, saving most of a full evaluation.

\begin{casebox}{Meta-Harness $|$ GPT-6 Luna $|$ HoVer $|$ first-round candidate i01c2 against $H_0$}
\casestep{1}{The normalized score becomes decisive after 70 tasks.} Meta-Harness evaluates every candidate on all 300 tasks. Under Ruler-SI, the normalized score passes two noise units within 20 tasks and keeps climbing. At 70 tasks, the gate predicts that continuing to the cap would reverse the decision with probability 0.033, below $\tau$. Ruler-SI therefore stops and applies the original rule to those 70 tasks, as Figure~\ref{fig:case_studies}(b) shows.
\begin{caserecord}{Ruler-SI}
at 70 tasks: paired gain $+18.6$ points, z $= 3.17$ \\
gate value: 0.033, below $\tau = 0.0595$ \\
decision: stop and accept
\end{caserecord}
\casestep{2}{The remaining tasks would not have changed the outcome.} Recorded outcomes on the remaining 230 tasks only strengthen the evidence.
\begin{caserecord}{Beyond the stop}
normalized score z from 80 to 300 tasks: between 3.3 and 7.0 \\
paired gain at 300 tasks: $+18.7$ points \\
tasks saved: 230 of 300
\end{caserecord}
\casestep{3}{The test set confirms the accepted candidate's gain.}
\begin{caserecord}{Outcome}
test set, candidate i01c2: $+14.1$ points against $H_0$, significantly better
\end{caserecord}
\end{casebox}

\noindent When the normalized score already lies several noise units from zero, evaluating the rest of the pool rarely changes the decision. The learned gate identifies these cases from the observed comparison outcomes.

\subsection{Fallback at the Cap}
\label{sec:case_cap}

\textbf{An open comparison defers to the original rule.}
This case shows a close comparison that neither stopping check ends early. Ruler-SI then leaves the choice to the original rule at the cap.

\begin{casebox}{TextGrad $|$ GPT-6 Luna $|$ HoVer $|$ candidate s11 against current best version s10}
\casestep{1}{Neither stopping check fires.} The shared budget account sets this step's cap to 139 tasks, 39 beyond the validation set. The normalized score stays between $-1$ and $+0.5$ noise units, above the early-rejection line, and the gate value stays above $\tau$ at every check, keeping the comparison open in Figure~\ref{fig:case_studies}(c).
\begin{caserecord}{Ruler-SI}
cap from the budget account: 139 tasks \\
normalized score z: between $-1.00$ and $+0.50$, above the early-rejection line \\
gate value: above $\tau = 0.0595$ at every check
\end{caserecord}
\casestep{2}{The original rule decides at the cap.}
\begin{caserecord}{At the cap}
paired gain over 139 tasks: $+1.4$ points \\
TextGrad's rule: keep if the paired gain is non-negative \\
decision: accept
\end{caserecord}
\casestep{3}{The test set confirms the gain.}
\begin{caserecord}{Outcome}
test set, candidate s11: $+6.2$ points against $H_0$, significantly better
\end{caserecord}
\end{casebox}

\noindent When neither stopping check fires, Ruler-SI spends the extra tasks permitted by the account and defers to the original rule. This candidate becomes Ruler-SI's final selection in the run, while TextGrad's own rule and every baseline deploy the incumbent s10, which gains $+4.8$ points on the test set.

\subsection{Lower Confidence Bound}
\label{sec:case_lcb}

\textbf{The lower confidence bound passes over an inflated leader.}
This case shows why Ruler-SI selects the final harness by its lower confidence bound rather than the highest observed mean.

\begin{casebox}{TextGrad $|$ Qwen3-14B $|$ HoVer $|$ final selection among six eligible candidates}
\casestep{1}{The highest mean rests on fewer tasks.} Candidate s12 achieves the highest paired gain over $H_0$ during search, yet on only 110 tasks. Candidate s02 gains slightly less across 210 tasks, yielding lower uncertainty and the highest lower confidence bound in Figure~\ref{fig:case_studies}(d).
\begin{caserecord}{Search, paired gain over $H_0$}
s12: $+6.4$ points on 110 tasks, LCB $-1.75$ \\
s02: $+5.2$ points on 210 tasks, LCB $-1.66$ \\
s11, original selection: $+1.8$ points on 110 tasks, LCB $-8.30$ \\
decision: deploy s02
\end{caserecord}
\casestep{2}{The test set favors the bound over the mean.}
\begin{caserecord}{Outcome}
s02, LCB selection: $+3.3$ points, significantly better \\
s12, highest mean: $+0.4$ points, not significant \\
s11, original selection: $-3.5$ points, significantly worse
\end{caserecord}
\end{casebox}

\noindent Among noisy candidates, raw sample means favor smaller, luckier evaluations. Ranking by the lower confidence bound weighs evidence volume alongside mean gain, deploying the only significantly better harness of the three.

\end{document}